\documentclass[letterpaper]{article} 
\usepackage{aaai2027}  
\usepackage[hyphens]{url}  
\usepackage{graphicx} 
\usepackage{natbib}  
\usepackage{caption} 
\usepackage{algorithm}
\usepackage{algorithmic}
\usepackage{amsfonts}
\usepackage{complexity}
\usepackage{multirow}
\usepackage{subcaption}

\usepackage{amsthm}
\usepackage{amsmath} 
\usepackage{amssymb} 
\usepackage{tikz} 
\usepackage{forest}
\usepackage{pgf}
\usetikzlibrary{arrows.meta}
\usepackage{thmtools}
\usepackage{thm-restate}

\theoremstyle{plain}

\theoremstyle{definition}
\newtheorem{definition}{Definition}
\newtheorem{example}{Example}

\newtheorem{remark}{Remark}

\usepackage{newfloat}
\usepackage{listings}
\DeclareCaptionStyle{ruled}{labelfont=normalfont,labelsep=colon,strut=off} 
\floatstyle{ruled}
\newfloat{listing}{tb}{lst}{}
\floatname{listing}{Listing}

\usepackage{booktabs}

\title{Quantifying Feature Criticality in Decision Trees: Complexity and Algorithms\\(Extended Version)}
\author{
    Xuanxiang Huang, Timothy van Bremen
}
\affiliations{
    Nanyang Technological University\\
    \{xuanxiang.huang,timothy.vanbremen\}@ntu.edu.sg
}

\newcommand{\fml}[1]{{\mathcal{#1}}}

\newcommand{\mbf}[1]{\ensuremath\mathbf{#1}}
\newcommand{\msf}[1]{\ensuremath\mathsf{#1}}
\newcommand{\mbb}[1]{\ensuremath\mathbb{#1}}
\newcommand{\mrm}[1]{\ensuremath\mathrm{#1}}

\newcommand{\oper}[1]{\ensuremath\mathsf{#1}}

\newcommand{\x}{\textbf{x}}

\newcommand{\X}{\textbf{X}}

\newcommand{\waxp}{\ensuremath\mathsf{WAXp}}
\newcommand{\wcxp}{\ensuremath\mathsf{WCXp}}

\newcommand{\bigand}{\bigwedge}

\newcommand{\var}{\oper{Var}}
\newcommand{\cls}{\oper{Cls}}
\newcommand{\pfr}{\mathsf{Pfr}}

\newcommand{\cri}{\ensuremath\mathsf{Crit}}
\newcommand{\cp}[1]{\msf{CP}_{#1}}

\newcounter{tableeqn}[table]

\DeclareMathOperator*{\lequiv}{\leftrightarrow}

\begin{document}

\maketitle

\begin{abstract}
Weak abductive explanations identify feature subsets $S \subseteq N$ that
are sufficient to guarantee a classifier's prediction, but they do not quantify
how critical individual features $i \in S$ are across the many sufficient
feature subsets that may exist.
We study this question for decision trees through \textit{criticality
probabilities}, which measure the likelihood a feature is critical when
sampling feature subsets containing it. A feature $i$ is \textit{critical}
for a subset $S \subseteq N$ when $S$ is sufficient for the prediction, but
removing $i$ from $S$ breaks sufficiency.
We study two criticality probabilities, denoted by $\cp{U}$ and $\cp{S}$,
based respectively on uniform and size-balanced sampling over feature subsets.
We show that exact computation of both quantities is $\#\cP$-hard for decision trees.
Despite this hardness, we develop two practical conjunctive normal form (CNF)
encodings that reduce $\cp{U}$ to ordinary model counting and $\cp{S}$ to
projected model counting under an exactly-$k$ cardinality constraint for each subset cardinality,
and empirically show their effectiveness.
\end{abstract}

\section{Introduction}\label{sec:intro}
In many decision-support applications, users want more than the predicted outcome:
they also want an explanation of the decision, in the form of a subset of 
features explaining why that outcome was obtained.
This is especially important in high-stakes settings such as credit approval,
insurance, and healthcare~\cite{DBLP:journals/natmi/Rudin19},
where decisions depend on several interacting features,
and acting on every relevant characteristic may be costly or impossible.
When multiple feature subsets can explain the same decision,
a more refined question arises: \emph{which features mattered the most?}

Explanations are often non-unique.
Different methods may highlight different explanations, and even the same method may admit
several explanations for a single instance~\cite{DBLP:conf/ijcai/ColnetM22}.
Hence, returning one explanation can hide a key distinction:
some features may play a minor role in a decision, whereas others may matter 
more. Users therefore need a principled way to rank features by their importance.

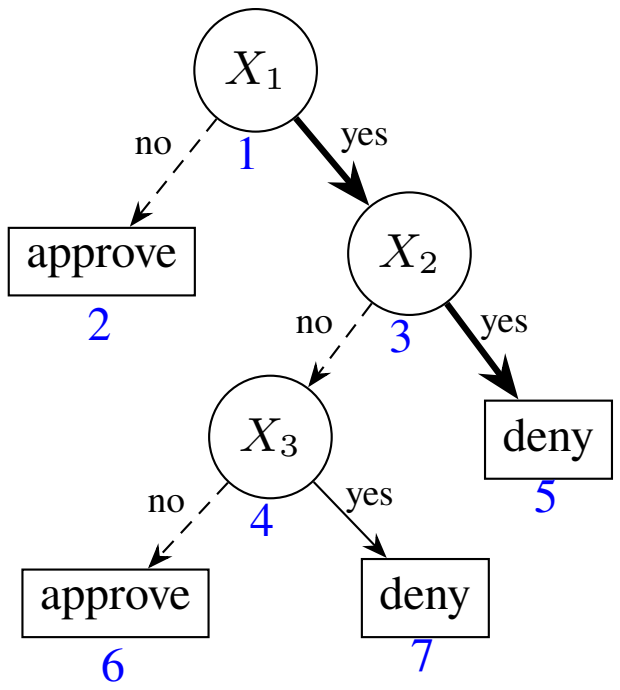
\begin{figure}[h]
\centering
\tikzset{
  0 my edge/.style={densely dashed, my edge},
  my edge/.style={-{Stealth[]}},
}
\tikzset{every label/.style={xshift=-0.35ex,
  yshift=-7ex,
  text width=1ex,
  align=right, inner sep=1pt, font=\footnotesize, text=blue}}
\tikzset{tlabel/.style={xshift=0.25ex, yshift=2ex, text width=1ex,
    align=right, inner sep=1pt, font=\footnotesize, text=blue}}
\forestset{
  BDT/.style={
    for tree={
      l=0.5cm, s sep=1.0cm,
      if n children=0{}{circle},
      draw,
      edge={my edge}, 
      if n=1{
        edge+={0 my edge}, 
      }{},
    }
  },
}

\begin{forest}
  BDT
  [{\small $X_1$}, label={1},
    [{\footnotesize approve},
      label={[xshift=0.25ex,yshift=2ex]2},
      edge label={node[near start,left,xshift=-0.75pt]
        {{\scriptsize no}}}
    ]
    [{\small $X_2$}, label={3},
      edge+={very thick},
      edge label={node[near start,right,xshift=1pt]
        {{\scriptsize yes}}}
      [{\small $X_3$}, label={4},
        edge label={node[near start,left,xshift=-0.75pt]
          {{\scriptsize no}}}
        [{\footnotesize approve},
          label={[xshift=0.25ex,yshift=2ex]6},
          edge label={node[near start,left,xshift=-0.75pt]
            {{\scriptsize no}}}
        ]
        [{\footnotesize deny},
          label={[xshift=0.25ex,yshift=2ex]7},
          edge label={node[near start,right,xshift=-1pt]
            {{\scriptsize yes}}}
        ]
      ]
      [{\footnotesize deny},
        label={[xshift=0.25ex,yshift=2ex]5},
        edge+={very thick},
        edge label={node[near start,right,xshift=-1pt]
          {{\scriptsize yes}}}
      ]
    ]
  ]
\end{forest}
\caption{A decision tree (DT) for the loan-approval scenario.
Variable $X_1$ indicates whether the applicant has a \emph{high debt ratio},
$X_2$ whether the applicant has a \emph{recent missed payment},
$X_3$ whether the applicant has \emph{low savings}, and
$X_4$ whether the applicant has a \emph{short employment history}.
The bold path corresponds to the applicant under consideration.}
\label{fig:running-tree}
\end{figure}

Consider the loan-approval scenario in Figure~\ref{fig:running-tree}.
An applicant with a \emph{high debt ratio}, a \emph{recent missed payment},
\emph{low savings}, and a \emph{short employment history} is denied the loan.
One explanation may point to high debt ratio together with recent missed payment,
while another may point to high debt ratio together with low savings.
Both explanations may be valid, yet they suggest different priorities:
high debt ratio may matter more,
since improving it could have a broader impact on the final decision
than modifying either of the other two.
If the applicant can act on only a few characteristics,
then knowing which features matter most is as important as receiving
an explanation.

These observations motivate the study of \emph{feature criticality}:
how often a feature is indispensable within feature subsets that preserve the prediction.
We study this question in the setting of \emph{formal explanations}
~\cite{DBLP:conf/aiia/IgnatievNA020,DBLP:conf/ecai/DarwicheH20,DBLP:conf/lics/Darwiche23,
DBLP:conf/aistats/AudemardLMS23,DBLP:conf/isola/MarquesSilva24,
DBLP:conf/kr/ArenasBBCS24,DBLP:conf/ijcai/AudemardLMS24,
DBLP:conf/icml/BassanELAK25,DBLP:conf/iclr/BassanEG25,
DBLP:journals/pacmmod/BarceloKRSV25},
specifically \emph{weak abductive explanations} (WAXps), i.e., sufficient feature subsets.
In this context, a feature $i\in S$ is \emph{critical} for a feature subset $S$
if $S$ is sufficient for the prediction but $S\setminus\{i\}$ is not.

Recent work developed a feature-importance framework that includes scores
obtained by aggregating feature criticality over feature subsets and relates
these scores to classical power indices~\cite{DBLP:journals/corr/abs-2405-11766}.
In that framework, the Banzhaf-style score aggregates criticality by sampling
subsets containing the target feature uniformly, whereas the Shapley-Shubik-style
score first samples a subset size uniformly and then samples a subset of that
size uniformly. We adopt these two aggregations and view them equivalently as
\emph{criticality probabilities} induced by the corresponding sampling distributions.
That framework does not study the computational complexity or exact
computation of these scores for specific model classes. Subsequent work
develops a sampling-based approximation of the corresponding Shapley-Shubik
score~\cite{DBLP:journals/corr/abs-2501-11429}. Nevertheless, exact,
model-aware computation of these probabilities remains largely unexplored.

We address this gap for decision trees.
Specifically, we study the computational complexity of the uniform and
size-balanced criticality probabilities and develop exact algorithms based on
model counting. Decision trees provide a natural starting point: they are widely
used and often interpretable~\cite{DBLP:journals/natmi/Rudin19}.

\paragraph{Our contributions}
We make the following contributions.
\begin{enumerate}
\item We study two feature criticality probabilities for decision-tree
explanations, obtained respectively from uniform and size-balanced sampling
over subsets containing the target feature, denoted by $\cp{U}$ and $\cp{S}$.
We show that computing either quantity exactly for decision trees is $\#\cP$-hard.
\item We develop two practical CNF encodings for exactly computing these probabilities on decision trees.
Under both encodings, $\cp{U}$ is computed by ordinary model counting,
whereas $\cp{S}$ requires a separate projected model count for each subset cardinality.
The first (ENC1) directly encodes the criticality condition
over the decision tree. The second (ENC2) extracts disagreement sets from paths
to opposite-label leaves and reduces the counting of critical subsets to the
difference of two hitting-set counts, each represented by a compact monotone CNF.
ENC2 is faster on more queries for both $\cp{U}$ and $\cp{S}$
and solves more $\cp{S}$ queries within the time limit,
while ENC1 remains faster on some queries.
\end{enumerate}

%
\section{Preliminaries} \label{sec:prelim}
\paragraph{Classification setting and decision trees}
We study explanations for predictions of deterministic classifiers.
Let $N=\{1,2,\dots,n\}$ be the feature indices,
$\X=\{X_1,\dots,X_n\}$ the set of feature variables,
and $C$ the set of class labels.
Each $X_i$ takes values $x_i$ from its domain $\mbb{X}_i$, which may be discrete or real-valued.
The feature space is $\mbb{X}=\mbb{X}_1\times\cdots\times\mbb{X}_n$.
We write $\x=(x_1,\ldots,x_n)$ for an arbitrary instance in $\mbb{X}$, and
$\mbf{v}=(v_1,\ldots,v_n)$ for the instance to be explained.
We let $\mbf{1}=(1,\dots,1)$ denote the all-ones vector.
For any $\x\in\mbb{X}$ and any index set $S\subseteq N$, let
$\X_S=\{X_i : i\in S\}$, and let $\x_S$ denote the restriction of $\x$ to $\X_S$.

We consider non-constant deterministic classification functions $f:\mbb{X}\to C$
represented by decision tree classifiers.
Decision trees are widely used in practice because they are both interpretable~\cite{DBLP:journals/natmi/Rudin19}%
\footnote{
While interpretability is a subjective notion, decision trees are widely regarded as one of the most interpretable model classes.
Yet, as observed in prior work, even ``interpretable'' models may still require explanation~\cite{DBLP:journals/frai/MarquesSilvaI23}.
}
and computationally tractable.
We formalize them as follows.

\begin{definition}[Decision tree~\cite{DBLP:journals/ml/Quinlan86}]
A \emph{decision tree} (DT) $T$ is a rooted binary tree where each internal node $u$
is labeled by a variable $X_i$. The two outgoing edges of $u$ are labeled by
disjoint subsets of $\mbb{X}_i$. These subsets jointly contain all values of
$X_i$ that are feasible given the tests on the root-to-$u$ path.
On input $\x$, the computation follows the unique outgoing edge whose label contains $x_i$.
The label of the reached leaf is denoted by $T(\x)$.
We allow the same feature to be tested multiple times along a root-to-leaf path.
\end{definition}
Throughout the paper, we slightly abuse notation and use $f$ to denote
both a classifier and the classification function it computes.
Similarly, we use $T$ to refer interchangeably to a DT structure and
its corresponding function, where the exact meaning is clear from context.

\paragraph{Disagreement sets}
Fix an input instance $\mbf{v}$ and let $c=T(\mbf{v})$.
Let $L^{\neq}$ be the set of leaves of $T$ whose label is different from $c$.
For a leaf $\ell\in L^{\neq}$, let $\pi(\ell)$ denote the root-to-$\ell$ path.
For each feature $i\in N$, define the \emph{path-feasibility region} of $X_i$ at $\ell$ by
$\pfr_{\ell,i} := \bigcap_{u\in \pi(\ell):\, \var(u)=i} B_u(\ell)$,
where $\var(u)$ is the variable labeling node $u$, and $B_u(\ell)\subseteq\mbb{X}_i$
is the edge label selected at $u$ on the path $\pi(\ell)$.
If $X_i$ is not tested on $\pi(\ell)$, we use the convention $\pfr_{\ell,i}:=\mbb{X}_i$.
Since $\ell$ is a leaf of the tree, its path is feasible, and hence each $\pfr_{\ell,i}$ is nonempty.
The \emph{disagreement set} of $\ell$ with respect to $\mbf{v}$ is
\footnote{Each disagreement set is a weak contrastive explanation (WCXp).}
\[
D_\ell(\mbf{v}) := \{i\in N : v_i \notin \pfr_{\ell,i}\}.
\]
For any $S\subseteq N$, the path $\pi(\ell)$ remains feasible after fixing
$\X_S=\mbf{v}_S$ iff $S\cap D_\ell(\mbf{v})=\emptyset$. Equivalently,
$S$ \emph{blocks} $\pi(\ell)$, and hence makes $\ell$ \emph{unreachable},
iff $S\cap D_\ell(\mbf{v})\neq\emptyset$.

\paragraph{Formal explanations}
Let $\fml{E}=(f,\mbf{v})$ denote the explanation problem for classifier $f$ and instance $\mbf{v}$.
We recall the notions of weak abductive and weak contrastive explanations.

\begin{definition}[Weak abductive and abductive explanations~\cite{DBLP:conf/aaai/IgnatievNM19}]
A set $S\subseteq N$ is a \emph{weak abductive explanation} (WAXp) if fixing the features in $S$
to their values in $\mbf{v}$ is sufficient to preserve the prediction of $f$.
Formally,
\begin{equation} \label{eq:waxp}
    \forall(\mbf{x}\in\mbb{X}).\left[\bigand\nolimits_{i\in S}(x_i=v_i)\right]\to(f(\mbf{x})=f(\mbf{v}))
\end{equation}
For convenience, we associate with~\eqref{eq:waxp} the predicate $\waxp$,
where $\waxp: 2^{N}\to\{0,1\}$ is parameterized by $\fml{E}$.
For every $S\subseteq N$, $\waxp(S;\fml{E})$ holds iff~\eqref{eq:waxp} holds.
An \emph{abductive explanation} (AXp)
\footnote{AXps are also known as \emph{sufficient explanations}~\cite{DBLP:conf/aaai/DarwicheJ22}.}
is a subset-minimal WAXp.
\end{definition}

\begin{definition}[Weak contrastive and contrastive explanations~\cite{DBLP:conf/aiia/IgnatievNA020}]
A set $S\subseteq N$ is a \emph{weak contrastive explanation} (WCXp) if changing only the features in $S$
may alter the prediction of $f$ on $\mbf{v}$.
Formally,
\begin{equation} \label{eq:wcxp}
    \exists(\mbf{x}\in\mbb{X}).\left[\bigand\nolimits_{i\in N\setminus S}(x_i=v_i)\right]\land(f(\mbf{x})\not=f(\mbf{v}))
\end{equation}
Analogously to $\waxp$, we write $\wcxp(S;\fml{E})$ for the predicate defined by~\eqref{eq:wcxp}.
A \emph{contrastive explanation} (CXp) is a subset-minimal WCXp.
\end{definition}

Both $\waxp(S;\fml{E})$ and $\wcxp(S;\fml{E})$ are monotone in $S$: enlarging $S$ preserves the predicate.

\paragraph{Duality between explanations}
Let $\fml{A}(\fml{E})$ and $\fml{C}(\fml{E})$ denote the sets of AXps and CXps
of the explanation problem $\fml{E}$, respectively.
It is known that $\fml{A}(\fml{E})$ is exactly the set of minimal hitting sets
of $\fml{C}(\fml{E})$, and vice versa~\cite{DBLP:conf/aiia/IgnatievNA020}.
Moreover, WAXps are exactly the hitting sets of $\fml{C}(\fml{E})$.

%
\section{Feature Criticality}
We adopt the feature criticality predicate from~\cite{DBLP:journals/corr/abs-2405-11766}.
\begin{definition}[Feature Criticality] \label{def:crit}
Given an explanation problem $\fml{E}$, a set $S\subseteq N$,
and a feature $i\in S$, define
\[
\cri(i,S;\fml{E}) := \waxp(S;\fml{E})\land\neg\waxp(S\setminus\{i\};\fml{E}).
\]
\end{definition}
Thus, feature $i$ is \emph{critical} for $S$ exactly when $S$ is sufficient to
preserve the prediction, but $S\setminus\{i\}$ is not. The Boolean predicate 
$\cri(i,S;\fml{E})$ is defined for \emph{all} subsets $S$ with $i\in S$.
\begin{example} \label{ex:running}
Consider the DT in Figure~\ref{fig:running-tree}.
For each feature $i$, value $1$ means \emph{yes} and value $0$ means \emph{no}.
The class labels are encoded as $0=\emph{approve}$ and $1=\emph{deny}$.
The tree computes
\[
T(X_1,X_2,X_3,X_4)=X_1\land(X_2\lor X_3),
\]
so $X_4$ is not tested.
Consider the instance $\mbf{v}=(1,1,1,1)$.
For $\mbf{v}$, the tree predicts class $1$, i.e., \emph{deny}.
The WAXps are:
\[
\{1,2\}\; \{1,3\}\; \{1,2,3\}\; \{1,2,4\}\; \{1,3,4\}\; \{1,2,3,4\}.
\]
Feature $1$ is critical for every WAXp.
By contrast, feature $2$ is critical only for $\{1,2\}$ and
$\{1,2,4\}$. Feature $3$ is critical only for
$\{1,3\}$ and $\{1,3,4\}$. Finally, feature $4$ is never critical.
\end{example}

\paragraph{Quantifying feature criticality}
We next aggregate the predicate $\cri(i,S;\fml{E})$ probabilistically.
For a fixed feature $i$, we consider a probability distribution over
$\{S\subseteq N : i\in S\}$ and ask:
if a set containing $i$ is sampled according to this distribution,
what is the probability that $i$ is critical for that set?
Under this view, a feature receives a higher value when it is critical for
more sampled subsets containing it.

\begin{definition}[Criticality Probability] \label{def:crit-prob}
Let $i\in N$, and let $\mu_i$ be a probability distribution over
$\{S\subseteq N : i\in S\}$.
The \emph{criticality probability} of $i$ for explanation problem
$\fml{E}$ under distribution $\mu_i$ is
\begin{equation} \label{eq:crit-prob}
\begin{aligned}
\cp{\mu}(i;\fml{E})
&:= \Pr_{S\sim\mu_i}\!\big[\cri(i,S;\fml{E})\big] \\
&= \sum_{S\subseteq N,\, i\in S} \mu_i(S)\cdot \cri(i,S;\fml{E}).
\end{aligned}
\end{equation}
\end{definition}
We consider two choices for $\mu_i$.

\paragraph{Uniform criticality probability}
The most direct choice is to treat all sets containing $i$ as equally likely:
\[
\mu_i(S)
:=
\frac{1}{2^{n-1}}
\quad
(\forall S\subseteq N,\ i\in S).
\]
The resulting criticality probability is
\[
\cp{U}(i;\fml{E})
:=
\sum_{S\subseteq N,\, i\in S}
\frac{\cri(i,S;\fml{E})}{2^{n-1}}.
\]

\paragraph{Size-balanced criticality probability}
Another choice is to treat all set sizes symmetrically.
Concretely, we first choose a size uniformly from $\{1,\dots,n\}$,
and then choose uniformly among the sets of that size containing $i$.
This yields
\[
\mu_i(S)
:=
\frac{1}{n\binom{n-1}{|S|-1}}
\qquad
(\forall S\subseteq N,\ i\in S),
\]
and the corresponding criticality probability
\[
\cp{S}(i;\fml{E})
:=
\sum_{S\subseteq N,\, i\in S}
\frac{\cri(i,S;\fml{E})}{n\binom{n-1}{|S|-1}}.
\]

The quantities $\cp{U}$ and $\cp{S}$ correspond to the Banzhaf- and
Shapley-Shubik-style scores of~\cite{DBLP:journals/corr/abs-2405-11766},
respectively, expressed here as criticality probabilities.

\begin{example}
For Example~\ref{ex:running}, we have:
$\cp{U}(1;\fml{E}) = \frac{3}{4}$,
$\cp{U}(2;\fml{E}) = \frac{1}{4}$,
$\cp{U}(3;\fml{E}) = \frac{1}{4}$,
$\cp{U}(4;\fml{E}) = 0$;
and
$\cp{S}(1;\fml{E}) = \frac{2}{3}$,
$\cp{S}(2;\fml{E}) = \frac{1}{6}$,
$\cp{S}(3;\fml{E}) = \frac{1}{6}$,
$\cp{S}(4;\fml{E}) = 0$.
Both criticality probabilities induce the same ordering $1 \succ 2 = 3 \succ 4$,
although their numerical values differ because they weight subset sizes differently.
\end{example}

Next, we analyze the complexity of computing these quantities for DTs,
and then present algorithms.


\section{Hardness of Quantifying Feature Criticality} \label{sec:thy}
We assume standard background on counting complexity,
in particular the class $\#\cP$~\cite{DBLP:books/daglib/0023084}.
Due to space constraints, we present only the main results and proof ideas.
Full proofs are deferred to the supplementary material.
We state the results for Boolean DTs ($T:\{0,1\}^n\to \{0,1\}$);
hardness results for general DTs follow immediately.

We first show that any set of size-two CXps can be realized by a Boolean DT.
\footnote{Similar DT constructions appear in
\cite{DBLP:journals/corr/abs-2509-17774}.
Here, we use the size-two case as a realization lemma to transfer
our counting-hardness results to DTs.}
\begin{restatable}{lemma}{dtCxpRealization} \label{lem:dt-cxp-realization}
Let $\fml{S} \subseteq \binom{N}{2}$ and $\fml{S}\neq \emptyset$.
Then one can construct, in polynomial time, a Boolean decision tree $T_{\fml{S}}$
and an instance $\mbf{1}\in\{0,1\}^n$ such that $T_{\fml{S}}(\mbf{1})=1$
and $\fml{C}(\fml{E})=\fml{S}$, where $\fml{E}=(T_{\fml{S}},\mbf{1})$
is the explanation problem induced by $T_{\fml{S}}$ and $\mbf{1}$.
Moreover, $|T_{\fml{S}}|=O(n^2)$.
\end{restatable}
\begin{proof}[Proof idea]
Build a Boolean DT whose main path follows the instance $\mbf{1}$.
For each pair $\{i,j\}\in\fml{S}$, add a side path that reaches a $0$-leaf
exactly when both $X_i$ and $X_j$ are flipped.
\end{proof}

This realization lemma lets us transfer hardness from size-two set systems
to DTs. We now use it to prove hardness for both $\cp{U}$ and $\cp{S}$.

\begin{restatable}{proposition}{cpUDTHardness} \label{prop:cpu-dt-hard}
Exact computation of $\cp{U}$ is $\#\cP$-hard for decision trees.
\end{restatable}
\begin{proof}[Proof idea]
We reduce from $\#\textsc{IndependentSet}$~\cite{DBLP:journals/ai/Roth96}.
Given a simple undirected graph $H=(V,E)$, add a fresh vertex $0$ adjacent to
every vertex of $H$, and take the edges of the resulting graph as the CXp
family. Then the WAXps are exactly the vertex covers, and subsets for which
feature $0$ is critical correspond to the nonempty independent sets of $H$.
By Lemma~\ref{lem:dt-cxp-realization}, this family can be realized
by a polynomial-size DT. Hence, exact computation of $\cp{U}$ recovers
the number of independent sets of $H$.
\end{proof}

\begin{restatable}{proposition}{cpSDTHardness} \label{prop:cps-dt-hard}
Exact computation of $\cp{S}$ is $\#\cP$-hard for decision trees.
\end{restatable}
\begin{proof}[Proof idea]
We give a polynomial-time Turing reduction from exact $\cp{U}$ to exact $\cp{S}$.
Given a CXp family, we add $t$ fresh singleton CXps.
These force every contributing set to include all the new features, while
preserving criticality on the original features, so all contributing set
sizes are shifted by $t$.
For $t=1,\ldots,n$, the resulting $\cp{S}$ values form a linear system
whose unknowns count original critical subsets of each size.
Solving it recovers $\cp{U}$.
For the families of Proposition~\ref{prop:cpu-dt-hard}, the added
singleton CXps are realized by appending a fresh-variable chain to the
main path in Lemma~\ref{lem:dt-cxp-realization}.
Thus the reduction preserves polynomial-size DT realizability, proving
$\#\cP$-hardness of exact $\cp{S}$ for DTs.
\end{proof}

\begin{remark}
Our hardness constructions yield Boolean DTs that test each feature
at most once per root-to-leaf path. These DTs can be converted to
free binary decision diagrams (FBDDs)
~\cite{DBLP:books/siam/Wegener00} as well as
deterministic decomposable negation normal forms (d-DNNFs)
~\cite{DBLP:journals/jair/DarwicheM02} in polynomial time,
preserving the Boolean function and feature set,
so both $\#\cP$-hardness results extend to FBDD and d-DNNF classifiers.
\end{remark}

%
\section{Algorithms for Feature Criticality} \label{sec:algs}
In this section, we present two exact CNF encodings, ENC1 and ENC2.
For $\cp{U}$, both use ordinary model counting~\cite{DBLP:series/faia/2009-185}.
For $\cp{S}$, exactly-$k$ cardinality constraints introduce auxiliary variables, so we use
projected model counting~\cite{DBLP:conf/sat/AzizCMS15}.

ENC1 is an explicit tree encoding: it introduces activation variables
for DT nodes and builds a CNF that directly represents $\cri(i,S;\fml{E})$.
ENC2 is a disagreement-set encoding: it extracts the disagreement sets $D_\ell(\mbf{v})$
for every $\ell\in L^{\neq}$ and reduces the counting of subsets $S$ satisfying $\cri(i,S;\fml{E})$
to the difference of two hitting-set counts, each encoded as a compact monotone CNF.
Experiments in Section~\ref{sec:res} show that ENC2 is faster on more
queries for both $\cp{U}$ and $\cp{S}$, while ENC1 remains faster on some queries.

\begin{table}[b]
\centering
\small
\setlength{\tabcolsep}{4pt}

\begin{tabular}{p{0.19\columnwidth}p{0.71\columnwidth}}
\toprule
Notation & Meaning \\
\midrule
\multicolumn{2}{l}{\textbf{Common}} \\
$P_j$ & selector; $P_j=1$ iff feature $j$ is fixed (i.e., $j\in S$) \\
\midrule
\multicolumn{2}{l}{\textbf{ENC1}} \\
$r_u^b$ & reachability of node $u$ in copy $b\in\{1,2\}$ \\
$d^b$ & whether copy $b$ blocks all $\pi(\ell)$ for $\ell\in L^{\neq}$ \\
$\Phi_i$ & CNF encoding of $\cri(i,S;E)$ \\
\midrule
\multicolumn{2}{l}{\textbf{ENC2}} \\
$\fml{D}_i^{\mrm{fix}}$ & reduced family after fixing $X_i=v_i$ \\
$\fml{D}_i^{\mrm{free}}$ & reduced family with feature $i$ left free \\
$V_i$ & features occurring in the reduced families \\
$\Phi_i^{\mrm{fix}}$, $\Phi_i^{\mrm{free}}$ & monotone CNFs for the two reduced families \\
\bottomrule
\end{tabular}

\caption{Main notation used in two encoding methods.}
\label{tab:encoding-notation}
\end{table}

Table~\ref{tab:encoding-notation} summarizes the main notation.
In both encodings, $P_j$ denotes a selector variable with $P_j=1$ meaning
that feature $j$ is fixed. ENC1 uses selectors for all features in $N$,
whereas ENC2 uses selectors only for features in $V_i$. We write $\mbf{P}$
for the selector variables of the current encoding.

Throughout this section, we fix an explanation problem $\fml{E}=(T,\mbf{v})$,
let $c=T(\mbf{v})$, and fix a target feature $i\in N$.

\subsection{ENC1: Explicit Tree Encoding}
ENC1 encodes $\cri(i,S;\fml{E})$ directly on the DT, following the two-copy scheme
of~\cite{DBLP:conf/aaai/HuangI023}. The first copy encodes $\waxp(S;\fml{E})$,
while the second encodes $\waxp(S\setminus\{i\};\fml{E})$. In each copy, the
corresponding fixed feature set is a WAXp exactly when no leaf in $L^{\neq}$
is reachable from the root; equivalently, all paths to leaves in $L^{\neq}$ are blocked.
Criticality is enforced by requiring the first WAXp condition to hold and the second to fail.

\paragraph{Variables}
ENC1 uses a selector $P_j$ for each feature $j\in N$. We write
$\mbf{P}=\{P_1,\dots,P_n\}$ for the selector variables. For each node $u$ of
$T$ and each copy $b\in\{1,2\}$, we use an activation variable $r_u^b$.
Intuitively, $r_u^b$ is true when $u$ remains reachable from the
root in copy $b$ after fixing the selected features in that copy.
We assume the root of $T$ is indexed by $1$. Finally, $d^b$
indicates whether copy $b$ blocks all paths to leaves in $L^{\neq}$.
Accordingly, $d^1$ indicates whether $S$ is a WAXp, and $d^2$
indicates whether $S\setminus\{i\}$ is a WAXp.

\paragraph{Constraints}
ENC1 explicitly encodes tree structure and how reachability propagates from the root to the leaves.
Let $\ell$ be a leaf, and let $p,q$ be adjacent nodes on the root-to-$\ell$
path, where $p$ is the parent of $q$ and $\var(p)=X_j$. If the branch from
$p$ to $q$ is labeled by $B_p(\ell)\subseteq\mbb{X}_j$ and $v_j\in B_p(\ell)$, then
\[
r_p^b \lequiv r_q^b.
\]
Otherwise, in the first copy,
\[
r_q^1 \lequiv (r_p^1 \land \neg P_j),
\]
while in the second copy,
\[
r_q^2 \lequiv
\begin{cases}
(r_p^2 \land \neg P_j) & \text{if}~ j\neq i,\\
r_p^2 & \text{if}~ j=i.
\end{cases}
\]
The special case $j=i$ appears because the second copy encodes
$\waxp(S\setminus\{i\};\fml{E})$: feature $i$ is not fixed there, although
$P_i$ is enforced to be true for the original set $S$.

For each copy,
\[
d^b \lequiv \bigand_{\ell\in L^{\neq}} \neg r_\ell^b,
\]
so $d^b$ holds iff no leaf in $L^{\neq}$ is reachable from the root in copy $b$.
Finally, we enforce $r_1^1$, $r_1^2$, $P_i$, and $d^1$ to be true, and $d^2$ to be false.
Let $\Phi_i$ denote the CNF obtained by clausifying these constraints.

\begin{example} \label{exm:enc1}
Returning to the example in Figure~\ref{fig:running-tree}, let $i=2$.
For the edge from node $1$ to node $3$, which is consistent with
$v_1$, ENC1 introduces $r_3^1\lequiv r_1^1$ and $r_3^2\lequiv r_1^2$.
The edge from node $1$ to the opposite-label leaf $2$ is inconsistent
with $v_1$, and hence $r_2^1\lequiv(r_1^1\land\neg P_1)$
and $r_2^2\lequiv(r_1^2\land\neg P_1)$.
For the inconsistent edge from node $3$ to node $4$, which tests the
variable $X_2$, the second copy leaves feature $2$ free, so
$r_4^1\lequiv(r_3^1\land\neg P_2)$ and $r_4^2\lequiv r_3^2$.
The constraints for the remaining nodes are analogous.
Finally, since nodes $2$ and $6$ are the opposite-label leaves,
$d^1\lequiv\neg r_2^1\land\neg r_6^1$, and analogously for $d^2$.
\end{example}

\paragraph{Counting}
We count satisfying assignments projected onto the selector variables
$\mbf{P}$, and write $\#_{\mbf{P}}(\Phi_i)$ for this projected model
count~\cite{DBLP:conf/sat/AzizCMS15,DBLP:conf/ijcai/SharmaRSM19}.
The projected counts give $\cp{U}$ and $\cp{S}$ directly:
\[
\cp{U}(i;\fml{E})=\frac{\#_{\mbf{P}}(\Phi_i)}{2^{n-1}},
\]
and
\[
\cp{S}(i;\fml{E})
=
\sum_{k=1}^{n}
\frac{\#_{\mbf{P}}\!\left(\Phi_i \land \sum_{j\in N} P_j = k\right)}
{n\binom{n-1}{k-1}}.
\]

In the base encoding $\Phi_i$, auxiliary variables are uniquely determined
by the selector variables $\mbf{P}$. Hence projected counting over
$\mbf{P}$ coincides with ordinary model counting.

\begin{restatable}{proposition}{uniqueExtension} \label{prop:unique-extension}
For ENC1, every assignment to the selector variables $\mbf{P}$ extends to
at most one satisfying assignment of the auxiliary variables of $\Phi_i$.
Hence, $\#_{\mbf{P}}(\Phi_i)=\#(\Phi_i)$.
\end{restatable}
\begin{proof}[Proof idea]
Under the direct clausification used here, fix an assignment to $\mbf{P}$.
Since $r_1^1$ and $r_1^2$ are fixed to true, the activation variables are
determined uniquely by top-down propagation through the tree. The only
special case is feature $i$ in the second copy, where $r_q^2\lequiv r_p^2$
since $i$ is not fixed there. The variables $d^1$ and $d^2$ are
uniquely determined by the leaf activations. Thus every assignment to $\mbf{P}$
has at most one satisfying extension, so $\#_{\mbf{P}}(\Phi_i)=\#(\Phi_i)$.
\end{proof}

Consequently, ordinary model counting suffices for $\cp{U}$. For $\cp{S}$,
clausified cardinality constraints may introduce auxiliary variables that
break unique extension, so we use projected model counting over $\mbf{P}$.

\begin{example}
In Example~\ref{exm:enc1}, $\Phi_2$ has two selector models,
corresponding to $\{1,2\}$ and $\{1,2,4\}$. Hence, $\cp{U}(2;\fml{E})=1/4$;
grouping by cardinality gives $\cp{S}(2;\fml{E})=1/6$.
\end{example}

\subsection{ENC2: Disagreement-Set Encoding}
While ENC1 explicitly encodes the reachability of $\ell\in L^{\neq}$ in
the DT, ENC2 summarizes this reachability information by disagreement sets.
This yields two compact monotone CNFs representing two hitting-set problems.

The key observation is that, for each $\ell\in L^{\neq}$,
$D_\ell(\mbf{v})$ contains exactly the features whose values in $\mbf{v}$
are inconsistent with the path $\pi(\ell)$.
Thus, fixing any $j\in D_\ell(\mbf{v})$ to $v_j$ blocks this path,
and a feature subset $S$ blocks all $\pi(\ell)$ for $\ell\in L^{\neq}$
exactly when it intersects every $D_\ell(\mbf{v})$ with $\ell\in L^{\neq}$.

\paragraph{Disagreement-set preprocessing}
Define $U_i := N\setminus\{i\}$, so that $S=R\cup\{i\}$ for some
$R\subseteq U_i$. We construct two reduced disagreement-set families:
\[
\begin{aligned}
\fml{D}_i^{\mrm{fix}}
&:= \min_{\subseteq}
\bigl\{D_\ell(\mbf{v}) : \ell\in L^{\neq},\;i\notin D_\ell(\mbf{v})\bigr\}, \\
\fml{D}_i^{\mrm{free}}
&:= \min_{\subseteq}
\bigl\{D_\ell(\mbf{v})\setminus\{i\} : \ell\in L^{\neq}\bigr\}.
\end{aligned}
\]
The family $\fml{D}_i^{\mrm{fix}}$ retains only the disagreement sets induced by paths
compatible with $X_i=v_i$, since fixing feature $i$ blocks every path $\pi(\ell)$
for which $i\in D_\ell(\mbf{v})$. In $\fml{D}_i^{\mrm{free}}$, feature $i$ is removed
from every $D_\ell(\mbf{v})$ because it is left free and therefore cannot be used by $R$
to block a path. The operator $\min_{\subseteq}$ removes duplicates and redundant supersets
while preserving the hitting sets. If $\emptyset$ occurs, $\min_{\subseteq}$
returns $\{\emptyset\}$, which admits no hitting set.
Accordingly, for every $R\subseteq U_i$,
\[
\begin{aligned}
\waxp(R\cup\{i\};\fml{E})
&\iff
(\forall F\in\fml{D}_i^{\mrm{fix}})\; R\cap F\neq\emptyset, \\
\waxp(R;\fml{E})
&\iff
(\forall F\in\fml{D}_i^{\mrm{free}})\; R\cap F\neq\emptyset.
\end{aligned}
\]

\paragraph{Monotone CNF encoding}
Let $V_i$ be the set of features occurring in
$\fml{D}_i^{\mrm{fix}}\cup\fml{D}_i^{\mrm{free}}$.
The two hitting-set problems above have direct monotone CNF encodings.
We use the common selector set $\mbf{P}_{V_i}:=\{P_j:j\in V_i\}$ for both CNFs.
All model counts below are taken over $\mbf{P}_{V_i}$.
Features in $U_i\setminus V_i$ do not occur in either CNF. Define
\[
\Phi_i^{\mrm{fix}}
:=
\bigwedge_{F\in\fml{D}_i^{\mrm{fix}}}
\left(\bigvee_{j\in F} P_j\right),
\quad
\Phi_i^{\mrm{free}}
:=
\bigwedge_{F\in\fml{D}_i^{\mrm{free}}}
\left(\bigvee_{j\in F} P_j\right).
\]
For every $Q\subseteq V_i$, let $\sigma_Q$ be the Boolean assignment to
$\mbf{P}_{V_i}$ defined by $\sigma_Q(P_j)=1$ iff $j\in Q$. Then
\[
\sigma_Q\models\Phi_i^{\mrm{fix}}
\iff
(\forall F\in\fml{D}_i^{\mrm{fix}})\;Q\cap F\neq\emptyset,
\]
and analogously for $\Phi_i^{\mrm{free}}$.

\begin{example} \label{exm:enc2}
Let $i=2$ in Figure~\ref{fig:running-tree}.
The opposite-label leaves are nodes $2$ and $6$, whose root-to-leaf paths
induce the disagreement sets $\{1\}$ and $\{2,3\}$, respectively. Hence,
$\fml{D}_2^{\mrm{fix}}=\{\{1\}\}$ and
$\fml{D}_2^{\mrm{free}}=\{\{1\},\{3\}\}$.
Therefore, $V_2=\{1,3\}$,
$\Phi_2^{\mrm{fix}}=P_1$, and
$\Phi_2^{\mrm{free}}=P_1\land P_3$.
\end{example}

One can instead build a single CNF encoding of
$\Phi_i^{\mrm{fix}}\land\neg\Phi_i^{\mrm{free}}$.
We keep the two formulas separate because each is a monotone CNF with a
direct sufficiency interpretation.

If $\fml{D}_i^{\mrm{fix}}=\fml{D}_i^{\mrm{free}}$, then no critical subset exists.
ENC2 then returns zero for both criticality probabilities without model counting.

\paragraph{Counting from monotone CNFs}
Let $W_i := U_i\setminus V_i$ and $q_i:=|W_i|=(n-1)-|V_i|$.
For every $Q\subseteq V_i$ and $Z\subseteq W_i$, no feature of $W_i$
occurs in $\Phi_i^{\mrm{fix}}$ or $\Phi_i^{\mrm{free}}$.
Hence criticality is independent of $Z$:
\[
\cri(i,Q\cup Z\cup\{i\};\fml{E})
\iff
\cri(i,Q\cup\{i\};\fml{E}).
\]
Moreover, every model of $\Phi_i^{\mrm{free}}$ is a model of
$\Phi_i^{\mrm{fix}}$: if $Q$ is sufficient without fixing feature $i$,
then $Q\cup\{i\}$ is also sufficient. Therefore, the subsets
$Q\subseteq V_i$ for which $i$ is critical are counted by
$\#(\Phi_i^{\mrm{fix}})-\#(\Phi_i^{\mrm{free}})$. Thus,
\begin{align*}
\cp{U}(i;\fml{E})
&=
\frac{2^{q_i}\bigl(\#(\Phi_i^{\mrm{fix}})-\#(\Phi_i^{\mrm{free}})\bigr)}{2^{n-1}} \\
&=
\frac{\#(\Phi_i^{\mrm{fix}})-\#(\Phi_i^{\mrm{free}})}{2^{|V_i|}}.
\end{align*}
Since both formulas contain only selector variables from $\mbf{P}_{V_i}$,
this requires at most two ordinary model counting calls.

For $\cp{S}$, unrestricted model counts are insufficient
because subsets of different sizes receive different weights.
We therefore compute two model counts for each subset cardinality.
Clausifying the cardinality constraints may introduce auxiliary variables,
so we use projected model counting over the selectors.
For each $k\in\{0,\dots,|V_i|\}$, define
\[
\begin{aligned}
\alpha_i(k) &:= \left| \left\{Q\subseteq V_i : |Q|=k,\; \sigma_Q\models\Phi_i^{\mrm{fix}}\right\}\right|, \\
\beta_i(k) &:= \left| \left\{Q\subseteq V_i : |Q|=k,\; \sigma_Q\models\Phi_i^{\mrm{free}}\right\}\right|.
\end{aligned}
\]
Here, $\alpha_i(k)$ counts the size-$k$ subsets $Q$ for which
$Q\cup\{i\}$ is sufficient, whereas $\beta_i(k)$ counts those for which
$Q$ is already sufficient. Since every set counted by $\beta_i(k)$ is
also counted by $\alpha_i(k)$, define
\[
\gamma_i(k):=\alpha_i(k)-\beta_i(k).
\]
Then $\gamma_i(k)$ is exactly the number of subsets $Q\subseteq V_i$ of size
$k$ such that $\cri(i,Q\cup\{i\};\fml{E})$ holds.
The features in $W_i$ do not affect criticality, but including them changes
the total subset size and therefore the weights in $\cp{S}$.

\begin{restatable}{proposition}{scoresFromCounts} \label{prop:score-from-counts}
The size-balanced criticality probability of feature $i$ satisfies
\[
\cp{S}(i;\fml{E})
=
\frac{1}{n}
\sum_{k=0}^{|V_i|}
\gamma_i(k)
\left(
\sum_{l=0}^{q_i}
\frac{\binom{q_i}{l}}{\binom{n-1}{k+l}}
\right).
\]
\end{restatable}
%

\begin{example}
In Example~\ref{exm:enc2}, $\#(\Phi_2^{\mrm{fix}})=2$ and
$\#(\Phi_2^{\mrm{free}})=1$, so their difference counts the reduced
critical subset $\{1\}$. Since $|V_2|=2$, this gives $\cp{U}(2;\fml{E})=(2-1)/4=1/4$.
Moreover, $q_2=1$ and $\gamma_2(1)=1$, yielding $\cp{S}(2;\fml{E})=1/6$.
\end{example}

%
\section{Experimental Results} \label{sec:res}
%
\begin{figure*}[t]
    \centering
    \includegraphics[width=0.48\linewidth]{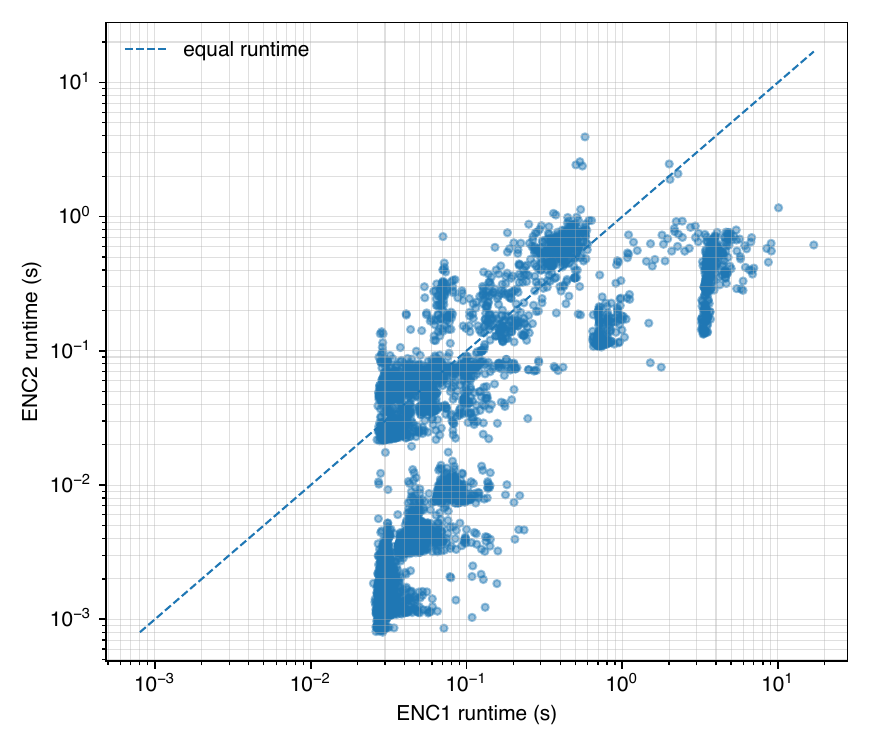}
    \hfill
    \includegraphics[width=0.48\linewidth]{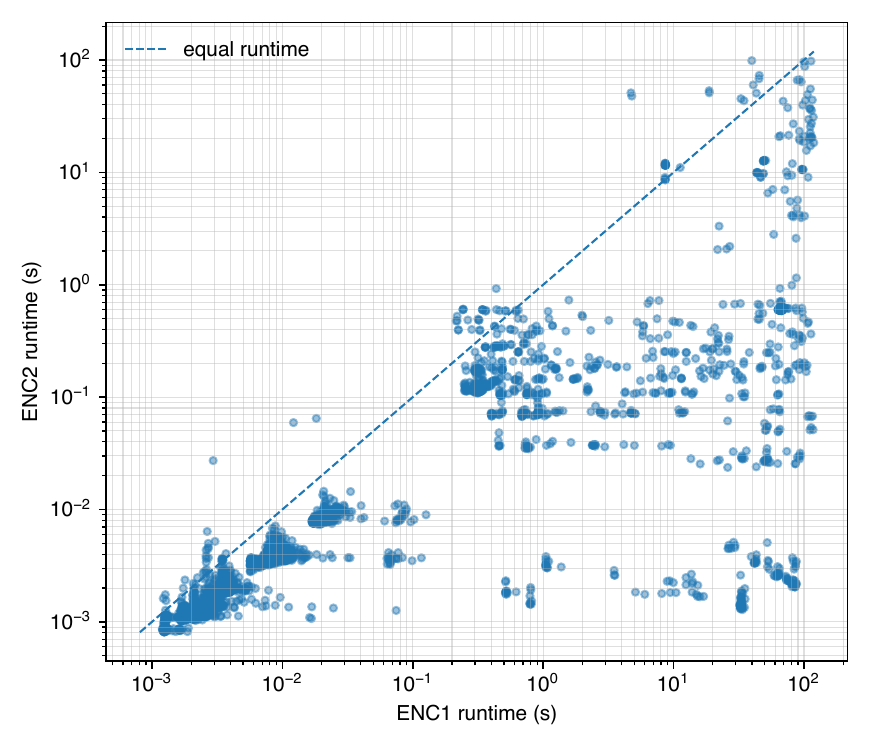}
    \caption{
    Runtime comparison between ENC1 and ENC2
    over jointly solved queries. Left: $\cp{U}$. Right: $\cp{S}$.
    The diagonal denotes equal runtime.
    }
    \label{fig:runtime_scatter}
\end{figure*}
\begin{figure}[t]
    \centering
    \includegraphics[width=\linewidth]{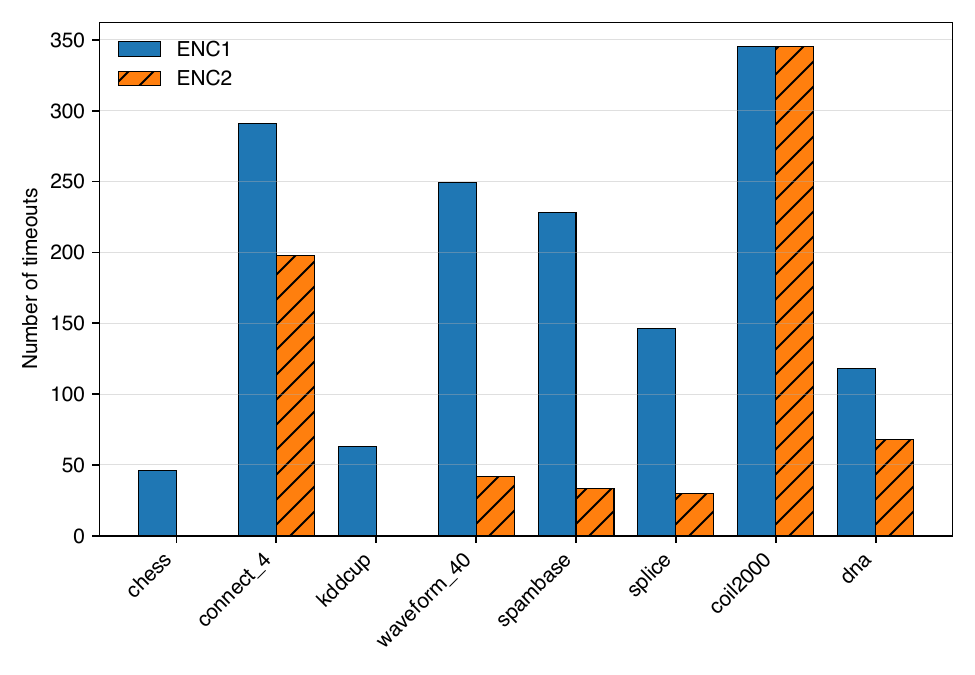}
    \caption{
    Timeout counts for computing $\cp{S}$ by dataset,
    omitting datasets with no timeouts for either encoding.
    }
    \label{fig:cps_timeouts}
\end{figure}
We evaluate the runtime performance of ENC1 and ENC2 for computing
$\cp{U}$ and $\cp{S}$ through three research questions (RQs).

We use non-image tabular PMLB classification datasets with
$30$--$200$ features~\cite{DBLP:journals/biodatamining/OlsonCOUM17}.
For each candidate dataset, we train a DT with \texttt{max\_depth}=15 using
scikit-learn~\cite{DBLP:journals/jmlr/PedregosaVGMTGBPWDVPCBPD11},
and retain trees with test accuracy at least $0.70$,
at least $20$ nodes, and at least $15$ tested features.
In the experiments, we restrict the explanation universe
to the distinct features tested by the learned DT, denoted $N_T$.
Features outside $N_T$ are dummy features with zero criticality
probability and are therefore omitted.
The retained benchmark contains $12$ datasets, with $35$--$180$ features,
$2$--$23$ classes, $35$--$11183$ tree nodes, and $15$--$94$ tested features.
For each retained dataset, we sample up to $30$ test instances and compute
$\cp{U}$ and $\cp{S}$ for up to $15$ randomly selected tested features per instance.

For both encodings, we generate CNF formulas with
PySAT~\cite{DBLP:conf/sat/IgnatievMM18} and compute model counts with
GANAK~\cite{DBLP:conf/ijcai/SharmaRSM19}. When projection is required,
we project onto the selector variables. As a correctness check, ENC1 and
ENC2 produced identical $\cp{U}$ and $\cp{S}$ values on all jointly solved queries.
Both implementations check for a zero criticality probability before counting:
ENC1 tests whether the base formula $\Phi_i$ is unsatisfiable, while
ENC2 checks whether $\fml{D}_i^{\mrm{fix}}=\fml{D}_i^{\mrm{free}}$.
Either condition implies that no critical subset exists, so both $\cp{U}$
and $\cp{S}$ are zero. For $\cp{S}$, we also check the satisfiability of each
cardinality-constrained formula before invoking GANAK.
We report total running time, including preprocessing, CNF construction,
SAT checks, cardinality encoding, and model counting, for both $\cp{U}$ and $\cp{S}$.
The supplementary material reports full DT and base CNF statistics, together
with median runtimes. It also examines whether $\cp{U}$ and $\cp{S}$ induce the same
feature ranking over the sampled features, using Kendall's tau to measure
agreement between the two rankings.
The proposed methods were implemented in Python.
\footnote{Source code: \url{https://github.com/XuanxiangHuang/DtFcp}.}
We impose a 120 second timeout for each feature-instance query.

\paragraph{RQ1: How do ENC1 and ENC2 perform on $\cp{U}$?}
Figure~\ref{fig:runtime_scatter} (left) compares their per-query runtimes
for computing $\cp{U}$.
No timeouts were observed. Points above the
diagonal correspond to queries where ENC1 is faster than
ENC2. Across all queries, ENC2 is faster on
$4197$ queries, while ENC1 is faster on $1203$ queries.
Nevertheless, both encodings are efficient on these benchmarks:
for each encoding, more than $5000$ queries are solved within one second.

\textbf{Takeaway for RQ1.}
Both encodings compute $\cp{U}$ efficiently, but ENC2 is generally
faster in our implementation.

\paragraph{RQ2: How do ENC1 and ENC2 perform on $\cp{S}$?}
Figure~\ref{fig:runtime_scatter} (right) compares their per-query runtimes
for jointly solved $\cp{S}$ queries.
Computing $\cp{S}$ is substantially more challenging than computing
$\cp{U}$, and its runtimes are more widely dispersed.
Out of $5400$ queries, $3891$ are solved by both encodings within the time limit.
Among these queries, ENC2 is faster on
$3808$ queries, whereas ENC1 is faster on $83$ queries.
ENC2 also has a lower median runtime on jointly solved queries in every dataset,
as reported in the supplementary material.
Figure~\ref{fig:cps_timeouts} shows that
timeouts are dataset-dependent: ENC2 has $716$ timeouts,
compared with $1486$ for ENC1.

\textbf{Takeaway for RQ2.}
ENC2 is faster on more jointly solved queries and has fewer timeouts,
although ENC1 remains faster on some individual queries.

\paragraph{RQ3: Why do ENC1 and ENC2 perform differently?}
%
\begin{table}[t]
\centering
\small

\begin{tabular}{p{0.16\columnwidth}p{0.74\columnwidth}}
\toprule
Encoding & Main characteristics \\
\midrule
ENC1 & No $D_\ell(\mbf{v})$ preprocessing; larger base CNFs in our
       benchmarks. A SAT check detects zero criticality probability. \\
ENC2 & Fewer selector variables; smaller base CNFs in our benchmarks.
       If $\fml{D}_i^{\mrm{fix}}=\fml{D}_i^{\mrm{free}}$,
       ENC2 returns zero without a SAT call. \\
\bottomrule
\end{tabular}

\caption{Comparison of ENC1 and ENC2.}
\label{tab:encoding-comparison}
\end{table}
%
Table~\ref{tab:encoding-comparison} summarizes the main differences between
the encodings. ENC1 directly encodes criticality in a single CNF, whereas
ENC2 uses two monotone CNFs over fewer selector variables.
Of the $5400$ queries, $2994$ have a zero criticality probability.
Both encodings identify these queries before counting.
ENC2 is faster on $2993$ of them for $\cp{U}$.
On the remaining $2406$ nonzero $\cp{U}$ queries, the comparison is nearly even:
ENC1 is faster on $1202$, and ENC2 on $1204$.
Thus, ENC2's overall advantage for $\cp{U}$ is concentrated
in zero-probability queries.
For nonzero $\cp{U}$ queries, ENC1 uses one counting call without
disagreement-set preprocessing, while ENC2 uses up to two calls on smaller formulas.
Formula size and call count alone do not determine which encoding is faster.
For $\cp{S}$, ENC2's advantage extends to nonzero queries:
it is faster on $847$ of the $897$ jointly solved nonzero queries.

The main bottleneck for $\cp{S}$ is projected model counting under
exactly-$k$ cardinality constraints, since satisfying assignments must be counted
separately for each subset cardinality. In our implementation, these
constraints are encoded using the \texttt{totalizer} encoding provided by PySAT,
which introduces auxiliary variables and clauses.
%
\begin{table}[h]
\centering
\small

\begin{tabular}{lrrrr}
\toprule
Dataset & $|N_T|$ & med. $|V_i|$ & ENC1 & ENC2 \\
\midrule
chess        & 30 & 8  & 10     \,/\, 2     & 6     \,/\, 15 \\
soybean      & 26 & 5  & 10     \,/\, 1     & 5     \,/\, 9  \\
tokyo1       & 21 & 3  & 9      \,/\, 1     & 2     \,/\, 3  \\
connect\_4   & 42 & 32 & 11     \,/\, $<1$     & 10    \,/\, 33 \\
kddcup       & 33 & 12 & 10     \,/\, 1     & 7     \,/\, 20 \\
waveform\_40 & 40 & 24 & 11     \,/\, $<1$     & 9     \,/\, 34 \\
spambase     & 45 & 25 & 11     \,/\, 1     & 9     \,/\, 38 \\
splice       & 51 & 16 & 11     \,/\, 2     & 8     \,/\, 34 \\
sonar        & 15 & 7  & 8      \,/\, 2     & 6     \,/\, 17 \\
authorship   & 19 & 8  & 9      \,/\, 2     & 6     \,/\, 15 \\
coil2000     & 75 & 58 & 13     \,/\, 1     & 12    \,/\, 56 \\
dna          & 94 & 22 & 13     \,/\, 6     & 9     \,/\, 47 \\
\bottomrule
\end{tabular}

\caption{
Cardinality encoding overhead for $\cp{S}$: number of tested features $|N_T|$,
median $|V_i|$, and, for each encoding, the added-auxiliary-variable/base-selector
ratio and added-clause/base-clause ratio.
Added variables and clauses are from the cardinality encoding only.
All values are rounded.
}
\label{tab:cpS-bottleneck}
\end{table}
%
Table~\ref{tab:cpS-bottleneck} reports representative peak cardinality encoding overhead
for the constraint $\sum_j P_j=\lfloor m/2\rfloor$, where $m=|N_T|$ for ENC1 and
$m=|V_i|$ for ENC2.
In the last two columns, each entry reports the added-auxiliary-variable/base-selector ratio
followed by the added-clause/base-clause ratio.
The table shows that $|V_i|$ is often much smaller than $|N_T|$, reducing the
\texttt{totalizer} encoding overhead for ENC2.
Nevertheless, cardinality encodings still introduce many auxiliary variables
relative to the selector variables, which must be projected away during model
counting. In addition, the added-clause/base-clause ratio can be large,
especially for ENC2 formulas. Thus, cardinality encodings
increase both CNF size and the projection burden,
explaining why $\cp{S}$ is substantially harder to compute than $\cp{U}$.
Alternative cardinality encodings, such as \texttt{kmtotalizer}, reduced
timeouts in some cases but did not remove this bottleneck; detailed results
are reported in the supplementary material.

\textbf{Takeaway for RQ3.}
For $\cp{U}$, ENC2 is faster on almost all zero-probability queries,
while each encoding is faster on about half of the nonzero queries.
For nonzero $\cp{U}$ queries, ENC1 uses one model counting call,
while ENC2 uses up to two calls on smaller formulas.
For $\cp{S}$, ENC2 is also faster on most jointly solved nonzero queries.
ENC2 uses fewer selectors, reducing the auxiliary variables
and clauses introduced by the \texttt{totalizer}, but still requires
up to two projected model counting calls per cardinality.

%
\section{Related Work} \label{sec:relw}
Several recent works study feature importance by aggregating AXps
~\cite{DBLP:conf/aaai/BiradarILVZ24,DBLP:conf/sat/YuFIS24}. Such scores
typically require AXp enumeration, for example to count AXps containing a
feature. By contrast, we aggregate whether a feature is pivotal for sufficiency
over WAXps, rather than whether it appears in minimal explanations.
Our work complements prior WAXp-based feature criticality studies
~\cite{DBLP:journals/corr/abs-2405-11766,DBLP:conf/aaai/LetoffeH025}
with complexity results and exact algorithms for computing criticality
probabilities in DTs via model counting.
Moreover, the NP-hardness result of~\cite{DBLP:conf/aaai/LetoffeH025}
for d-DNNFs does not imply our $\#\cP$-hardness results for Boolean DTs.
Our methods also differ from the sampling-based approximation of
~\cite{DBLP:journals/corr/abs-2501-11429}.

In a standard explanation encoding, the classifier and a change of
prediction are encoded as hard constraints, while feature-fixing
constraints $x_i=v_i$ are soft.
AXps and CXps then correspond to minimal unsatisfiable subsets (MUSes)
and minimal correction subsets (MCSes) of the soft constraints,
respectively~\cite{DBLP:conf/rweb/Silva22,DBLP:conf/isola/MarquesSilva24}.
This correspondence connects formal explanations with the literature
on inconsistency measures~\cite{DBLP:journals/ai/HunterK10}.
Recent work approximates Shapley-Shubik clause importance
using permutation sampling with SAT checks
~\cite{DBLP:conf/jelia/MartinezNaredoMMM25} and derives bounds
on clause importance from partially enumerated MUSes and
MCSes~\cite{DBLP:conf/sat/Martinez-Naredo26}.

%
\section{Conclusion and Future Work} \label{sec:conc}
We studied two feature criticality probabilities for DT
explanations and showed that computing either exactly is $\#\cP$-hard.
We developed two exact CNF encodings: an explicit tree encoding and a
disagreement-set encoding. Under both, computing $\cp{U}$ reduces to ordinary
model counting, whereas computing $\cp{S}$ reduces to 
projected model counting under exactly-$k$ cardinality constraints.
Experiments show that $\cp{U}$ is efficiently computable on the tested DTs,
whereas $\cp{S}$ is harder because its cardinality constraints introduce
auxiliary variables that must be projected away during model counting.
Addressing this bottleneck is an important direction for future work.
Overall, to our knowledge, these results provide the first exact algorithms
and complexity analysis for feature criticality probabilities in DTs.


\section*{Acknowledgments}
This research is supported by Nanyang Technological University,
Singapore through a Start-up Grant, and by the Ministry of Education,
Singapore, under its Academic Research Fund Tier 1 Seed Grant (RS04/25).
Any opinions, findings and conclusions or recommendations expressed
in this material are those of the author(s) and do not reflect the
views of the Ministry of Education, Singapore.

Xuanxiang Huang thanks Jo{\~a}o Marques-Silva for valuable early
discussions on feature importance scores for decision
trees and on proof ideas related to Lemma~1.

\section*{Disclosure of AI Use}
The authors used ChatGPT (OpenAI) and Gemini (Google)
to improve the manuscript's grammar and to assist with code debugging.
The authors reviewed and approved all changes and
take full responsibility for the manuscript and code.

\bibliography{refs}

\clearpage
\appendix

\onecolumn

\section{Supplemental Materials} \label{sec:app}

\subsection{Proofs of Lemmas and Propositions}
\dtCxpRealization*

\begin{proof}
Construct $T_{\fml{S}}$ as follows. 
\begin{enumerate}
\item
Create the main path
\[
X_1 \overset{1}{\to} X_2 \overset{1}{\to} \cdots \overset{1}{\to} X_n \overset{1}{\to} 1
\]
corresponding to the reference instance $\mbf{1}$.
\item
For each $i\in\{1,\dots,n-1\}$, let the $0$-child of the main-path node $X_i$
be the root of a side path
\[
X_{i+1} \overset{1}{\to} X_{i+2} \overset{1}{\to} \dots \overset{1}{\to} X_n.
\]
\item
For each node $X_j$ ($j>i$) in the side path rooted at $X_i$:
\begin{itemize}
\item if $\{i,j\}\in\fml{S}$, let its $0$-child be a leaf labeled $0$;
\item if $\{i,j\}\notin\fml{S}$, let its $0$-child be a leaf labeled $1$;
\item let its $1$-child continue to the next variable in the side path.
\end{itemize}
\item
If a side path reaches its end without taking a $0$-edge, terminate it at a leaf labeled $1$.
Also let the $0$-child of the last main-path node $X_n$ be a leaf labeled $1$.
\end{enumerate}

The main path contains $n$ internal nodes, and the side path rooted at
$X_i$ contains $n-i$ internal nodes. Hence the total number of internal
nodes is
\[
n+\sum_{i=1}^{n-1}(n-i)
= n+\frac{n(n-1)}{2}
= O(n^2).
\]
Since every internal node has two children, the number of leaves is also
$O(n^2)$. So $|T_{\fml{S}}|=O(n^2)$. Moreover, the construction
examines each pair $\{i,j\}$ at most once and thus runs in polynomial time.

Clearly $T_{\fml{S}}(\mbf{1})=1$. To prove that
\[
\fml{C}(\fml{E})=\fml{S},
\]
we first show that $\fml{S}\subseteq \fml{C}(\fml{E})$ and
then $\fml{C}(\fml{E})\subseteq \fml{S}$.

For any arbitrary $S\in\fml{S}$, let $S=\{i,j\}$ with $i<j$.
Since the reference instance is $\mbf{1}=(1,\dots,1)$, consider the assignment
that flips exactly $X_i$ and $X_j$ from $1$ to $0$, while keeping all other variables equal to $1$.
By construction of $T_{\fml{S}}$, the execution first follows the main path until $X_i$,
then takes the $0$-child of $X_i$ into the $i$-side path, follows only $1$-edges until reaching $X_j$,
and finally takes the $0$-child of $X_j$ to a leaf labeled $0$.
Hence $\{i,j\}$ is a weak CXp for the explanation problem $\fml{E}$.

Clearly, $\emptyset$ is not a weak CXp.
To show subset-minimality, it suffices to show that neither $\{i\}$ nor $\{j\}$ is a weak CXp.
If only $X_i$ is flipped to $0$, then after entering the $i$-side path, all later tested variables remain fixed to $1$,
so the execution follows only $1$-edges and terminates at a leaf labeled $1$.
Thus $\{i\}$ is not a weak CXp.
Similarly, if only $X_j$ is flipped to $0$, then the execution follows the main path until $X_j$,
takes the $0$-child of $X_j$, and again all later tested variables remain fixed to $1$,
so the execution terminates at a leaf labeled $1$.
Thus $\{j\}$ is not a weak CXp.
Thus, $\fml{S}\subseteq \fml{C}(\fml{E})$.

For the reverse inclusion, let $S\in \fml{C}(\fml{E})$.
Then $S$ is a weak CXp, so there exists an assignment $\mbf{z}$ such that
$z_k=1$ for all $k\notin S$ and $T_{\fml{S}}(\mbf{z})=0$.
By construction of $T_{\fml{S}}$, reaching a $0$-leaf requires first taking the $0$-edge of
some main-path variable $X_i$, and then taking the $0$-edge of some later
variable $X_j$ on the side path rooted at $X_i$, where $\{i,j\}\in\fml{S}$.
Hence $\mbf{z}$ must set both $X_i$ and $X_j$ to $0$ for some
$\{i,j\}\in\fml{S}$.
Since all variables outside $S$ are fixed to $1$, it follows that
$\{i,j\}\subseteq S$.
Because $S$ is subset-minimal, we must have $S=\{i,j\}$.
Therefore $S\in\fml{S}$, proving that $\fml{C}(\fml{E})\subseteq \fml{S}$.

Therefore we prove that $\fml{C}(\fml{E})=\fml{S}$.
\end{proof}

\cpUDTHardness*

\begin{proof}
We reduce from $\#\textsc{IndependentSet}$, which is $\#\cP$-hard~\cite{DBLP:journals/ai/Roth96}.
Let $H=(V,E)$ be a simple undirected graph with $V=N$ and $|N|=n\geq 1$.
Construct a new graph
\[
G = (V\cup\{0\},\, E\cup\{\{0,j\} : j\in V\}),
\]
i.e. $G$ is obtained from $H$ by adding a fresh vertex $0$ adjacent to every vertex of $H$.
Let $\fml{S}:=E(G)\neq\emptyset$.
By a relabeling of features, Lemma~\ref{lem:dt-cxp-realization}
applies to $\fml{S}$ over the feature set $V\cup\{0\}$ and constructs in
polynomial time a decision tree $T_{\fml{S}}$ and an instance
$\mbf{1}\in\{0,1\}^{n+1}$ such that $T_{\fml{S}}(\mbf{1})=1$ and
$\fml{C}(\fml{E})=\fml{S}$, where $\fml{E}=(T_{\fml{S}},\mbf{1})$.

Since WAXps are exactly the hitting sets of CXps,
it follows that a set $S\subseteq V\cup\{0\}$ is a WAXp iff it is a hitting set of $\fml{S}$,
i.e. iff it is a vertex cover of $G$.

Now consider feature $0$. By definition,
\[
\cp{U}(0;\fml{E})
= \sum_{S\subseteq V\cup\{0\},\,0\in S}
\frac{\cri(0,S;\fml{E})}{2^n}.
\]
Since the constructed explanation problem has $n+1$ features, the uniform distribution over subsets
containing feature $0$ assigns weight $1/2^n$ to each such subset.
Moreover, $\cri(0,S;\fml{E})=1$ iff $S$ is a WAXp and $S\setminus\{0\}$ is not a WAXp.
This means that $2^n\cdot \cp{U}(0;\fml{E})$ is exactly the number of vertex covers $S$ of $G$
such that $0\in S$ and $S\setminus\{0\}$ is not a vertex cover of $G$.
We next show that such sets $S$ are in bijection with the nonempty independent sets of $H$.

Let $S$ be a vertex cover of $G$ such that $0\in S$ and $S\setminus\{0\}$ is not a vertex cover.
Define
\[
I := (V\cup\{0\})\setminus S.
\]
Since $0\in S$, we have $I\subseteq V$.
Because $S$ is a vertex cover of $G$, the set $I$ is an independent set of $G$, and thus also an independent set of $H$.
Furthermore, $S\setminus\{0\}$ is not a vertex cover, so $(V\cup\{0\})\setminus (S\setminus\{0\})=I\cup\{0\}$ is not an independent set of $G$.
Since $0$ is adjacent to every vertex of $V$, the set $I\cup\{0\}$ fails to be independent exactly when $I$ contains some vertex of $V$.
If $I=\emptyset$, then $I\cup\{0\}=\{0\}$ is independent; if $I\neq\emptyset$, then for any $u\in I$, the edge $\{0,u\}$ belongs to $G$, so $I\cup\{0\}$ is not independent.
Thus, $I\neq\emptyset$.

Conversely, let $I\subseteq V$ be a nonempty independent set of $H$, and define
\[
S := (V\cup\{0\})\setminus I,
\]
then $0\in S$.
Since $I$ is independent in $H$, and $0\notin I$, the set $I$ is also independent in $G$, so $S$ is a vertex cover of $G$.
But $I\neq\emptyset$, and $0$ is adjacent to every vertex of $V$, so $I\cup\{0\}$ is not independent in $G$.
Therefore, $S\setminus\{0\}$ is not a vertex cover of $G$. We get
\[
2^n\cdot \cp{U}(0;\fml{E}) = \#\textsc{IndependentSet}(H)-1.
\]
Therefore,
\[
\#\textsc{IndependentSet}(H) = 2^n\cdot \cp{U}(0;\fml{E}) + 1.
\]
Since $T_{\fml{S}}$ is constructible in polynomial time, exact computation of
$\cp{U}$ for decision trees is $\#\cP$-hard.
\end{proof}

\cpSDTHardness*

\begin{proof}
We prove the result in two steps. First, we show that exact computation of
$\cp{S}$ is at least as hard as exact computation of $\cp{U}$ when the full CXp family is given.
Then we apply this reduction to the CXp families used in
the proof of Proposition~\ref{prop:cpu-dt-hard} and realize the resulting
families by polynomial-size decision trees.

Let $\fml{E}$ be an explanation problem whose full set of CXps is $\fml{S}$
over the Boolean feature set $N$, and fix a feature $i\in N$.
For each $t\in \{1,\dots,n\}$, introduce fresh Boolean features
\[
Z_t=\{1',\dots,t'\},
\]
and define a new CXp family
\[
\fml{S}_t := \fml{S}\cup\{\{1'\},\dots,\{t'\}\}.
\]
Let $\fml{E}_t$ be the explanation problem whose full set of CXps is $\fml{S}_t$.

For each $s\in N$, define
\[
c_s := \left|\left\{S\subseteq N : i\in S,\ \cri(i,S;\fml{E})=1,\ |S|=s\right\}\right|.
\]
Thus, $c_s$ counts the sets $S$ of size $s$ in $\fml{E}$
that contain $i$ and for which $i$ is critical.

We first show that adding the singleton CXps $\{1'\},\dots,\{t'\}$
does not affect whether $i$ is critical for the original problem $\fml{E}$.
It only forces every contributing set in the new instance
to include all features in $Z_t$.

Consider any set $T\subseteq N\cup Z_t$.
If $\waxp(T;\fml{E}_t)=1$, then $T$ must hit every set in $\fml{S}_t$.
In particular, $T$ must contain every feature in $Z_t$, since otherwise
it would miss one of the singleton CXps $\{j'\}$.
Once all features in $Z_t$ are included, the only remaining CXps to hit
are those in the original family $\fml{S}$.
Therefore, for every $T$ containing $Z_t$,
\[
\waxp(T;\fml{E}_t)=\waxp(T\setminus Z_t;\fml{E}).
\]
Now let $S\subseteq N$ with $i\in S$.
Applying the previous observation to $T=S\cup Z_t$ and to
$T=(S\setminus\{i\})\cup Z_t$, we get
\[
\waxp(S\cup Z_t;\fml{E}_t)=\waxp(S;\fml{E})
\quad\text{and}\quad
\waxp((S\setminus\{i\})\cup Z_t;\fml{E}_t)=\waxp(S\setminus\{i\};\fml{E}).
\]
Hence
\[
\cri(i,S\cup Z_t;\fml{E}_t)
=
\cri(i,S;\fml{E}).
\]
Every set $S\subseteq N$ corresponds to a unique set $S\cup Z_t\subseteq N\cup Z_t$.
Conversely, every set $T\subseteq N\cup Z_t$ with $Z_t\subseteq T$
can be written uniquely as $T=S\cup Z_t$ for some $S\subseteq N$.
Note that if a set $T\subseteq N\cup Z_t$ does not contain all
features in $Z_t$, then $T$ misses some singleton CXp $\{j'\}$.
So $\waxp(T;\fml{E}_t)=0$, and also
$\waxp(T\setminus\{i\};\fml{E}_t)=0$.
Thus $\cri(i,T;\fml{E}_t)=0$.

For any $S\subseteq N$ with size $s$,
we have $|S\cup Z_t|=s+t$, and the contribution of $S\cup Z_t$ to
$\cp{S}(i;\fml{E}_t)$ is
\[
\frac{\cri(i,S\cup Z_t;\fml{E}_t)}
{(n+t)\binom{n+t-1}{s+t-1}}
=
\frac{\cri(i,S;\fml{E})}
{(n+t)\binom{n+t-1}{s+t-1}}.
\]
Grouping together all contributing sets of the same size $s$, we obtain
\[
\cp{S}(i;\fml{E}_t)
=
\sum_{s=1}^n
c_s\cdot
\frac{1}{(n+t)\binom{n+t-1}{s+t-1}}.
\]
Assuming access to an oracle for exact computation of $\cp{S}$, for each
$t=1,\dots,n$, we query it on $(\fml{E}_t,i)$ and obtain
\[
q_t:=\cp{S}(i;\fml{E}_t).
\]
Then the values $q_1,\dots,q_n$ define a system of $n$ linear equations in the unknowns $c_1,\dots,c_n$:
\[
q_t
=
\sum_{s=1}^n
c_s\cdot
\frac{1}{(n+t)\binom{n+t-1}{s+t-1}},
\quad t=1,\dots,n.
\]
Now multiply both sides by $\frac{(n+t)!}{t!}$.
Since
\[
(n+t)\binom{n+t-1}{s+t-1}
=
\frac{(n+t)!}{(s+t-1)!(n-s)!},
\]
we obtain
\[
r_t := \frac{(n+t)!}{t!}\,q_t
= \sum_{s=1}^n c_s\,(n-s)!\,\frac{(s+t-1)!}{t!}.
\]
For each $s\in N$, define
\[
p_s(t):=\frac{(s+t-1)!}{t!},
\quad
d_s:=c_s\,(n-s)!.
\]
Then
\[
r_t=\sum_{s=1}^n d_s\,p_s(t),
\quad t=1,\dots,n.
\]
Equivalently,
\[
\begin{bmatrix}
r_1\\
r_2\\
\vdots\\
r_n
\end{bmatrix}
=
\begin{bmatrix}
p_1(1) & p_2(1) & \cdots & p_n(1)\\
p_1(2) & p_2(2) & \cdots & p_n(2)\\
\vdots & \vdots & \ddots & \vdots\\
p_1(n) & p_2(n) & \cdots & p_n(n)
\end{bmatrix}
\begin{bmatrix}
d_1\\
d_2\\
\vdots\\
d_n
\end{bmatrix}.
\]
Let the coefficient matrix be $M := (p_s(t))_{t,s\in N}$.
For each $s\in N$,
\[
p_s(t)
= \frac{(s+t-1)!}{t!}
=
\begin{cases}
1, & \text{if } s=1,\\[2mm]
(t+1)(t+2)\cdots(t+s-1), & \text{if } s\ge 2.
\end{cases}
\]
Hence $p_s(t)$ is a polynomial in $t$ of degree $s-1$.
Therefore the polynomials $p_1(t),p_2(t),\dots,p_n(t)$
have distinct degrees $0,1,\dots,n-1$, and are linearly independent.

For each $s\in N$, the $s$-th column of $M$ is the vector $(p_s(1),p_s(2),\dots,p_s(n))^{\top}$.
We show that these column vectors are linearly independent.
By definition, the columns are linearly independent if the only way to get the zero vector by a linear combination of them is to use all-zero coefficients.
Suppose that scalars $a_1,\dots,a_n$ satisfy
\[
\sum_{s=1}^n a_s
\begin{bmatrix}
p_s(1)\\
p_s(2)\\
\vdots\\
p_s(n)
\end{bmatrix}
=
\begin{bmatrix}
0\\
0\\
\vdots\\
0
\end{bmatrix}.
\]
Then, for each $t=1,\dots,n$, we have $\sum_{s=1}^n a_s p_s(t)=0$. Let
\[
g(t) := \sum_{s=1}^n a_s p_s(t).
\]
$g(t)$ is a polynomial because each $p_s(t)$ is a polynomial, and a linear combination of polynomials is still a polynomial.
Moreover, the polynomial $g$ is of degree at most $n-1$.
Then $g(1)=g(2)=\cdots=g(n)=0$, so the polynomial $g$ has $n$ distinct roots, namely $1,\dots,n$.
Since $g$ has degree at most $n-1$, and a nonzero polynomial
of degree at most $n-1$ can have at most $n-1$ distinct roots, it follows
that $g$ is the zero polynomial.
Since $p_1(t),\dots,p_n(t)$ are linearly independent, it follows that $a_1=\cdots=a_n=0$.
Thus the columns of $M$ are linearly independent, and therefore $M$ is invertible.

Since this is an $n\times n$ linear system with explicitly computable rational coefficients,
the values $d_1,\dots,d_n$ can be computed exactly in polynomial time
using standard algorithms for solving linear systems.
Since $d_s=c_s\,(n-s)!$ and $(n-s)!\neq 0$ is known for each $s$,
the values $c_1,\dots,c_n$ can then be recovered directly.
Finally, by definition,
\[
\cp{U}(i;\fml{E})
=
\sum_{S\subseteq N,\,i\in S}
\frac{\cri(i,S;\fml{E})}{2^{n-1}}
=
\frac{1}{2^{n-1}}\sum_{s=1}^n c_s.
\]
Thus, we obtain a polynomial-time Turing reduction from exact computation
of $\cp{U}$ to exact computation of $\cp{S}$.
So exact computation of $\cp{S}$ is at least as hard as exact computation of $\cp{U}$.

It remains to transfer this reduction to decision trees. In the proof of
Proposition~\ref{prop:cpu-dt-hard}, the hard instances for $\cp{U}$ are
given by size-two CXp families.
Applying the construction above only adds fresh singleton CXps.
The singleton CXps can be realized by replacing the final $1$-leaf of the main path
in the construction of Lemma~\ref{lem:dt-cxp-realization} with a chain testing all
the fresh variables $X'_1,\ldots,X'_t$. For each fresh variable $X'_j$,
the $0$-branch goes to an opposite-label leaf and the $1$-branch continues
along the chain. The final $1$-leaf is labeled $T(\mbf{v})$. Since the reference
instance $\mbf{v}$ is $\mbf{1}$, flipping $X'_j$ alone reaches an opposite-label
leaf, so $\{j'\}$ is a CXp. The original size-two CXps are unchanged, and any CXp
containing a fresh variable is non-minimal unless it is the corresponding singleton.
Thus the enlarged family $\fml{S}\cup\{\{1'\},\ldots,\{t'\}\}$
is realizable by a polynomial-size Boolean decision tree.

Therefore, there is a polynomial-time Turing reduction from exact $\cp{U}$ computation 
on the decision tree instances of Proposition~\ref{prop:cpu-dt-hard} to exact $\cp{S}$
computation on decision trees. Since exact $\cp{U}$ is $\#\cP$-hard on these instances,
exact $\cp{S}$ is also $\#\cP$-hard.
\end{proof}

\uniqueExtension*

\begin{proof}
Fix an assignment to $\mbf{P}$.
We clausify each constraint directly, without introducing
auxiliary variables beyond $r_u^b$ and $d^b$.
Since the root activation variables $r_1^1$ and $r_1^2$ are fixed to true,
we determine all activation variables top-down along the tree.

By induction on the depth of a node $u$.
For the root, the value is fixed.
Now let $q$ be a child of $p$, and suppose that the activation variable of $p$
has already been determined.
If the branch from $p$ to $q$ is consistent with $\mbf{v}$, then the encoding
contains $r_q^b \lequiv r_p^b$, so $r_q^b$ is uniquely determined.
If the branch is inconsistent with $\mbf{v}$ and $\var(p)=X_j$, then in copy 1
we have
\[
r_q^1 \lequiv (r_p^1 \land \neg P_j),
\]
and in copy 2 we have
\[
r_q^2 \lequiv (r_p^2 \land \neg P_j)\quad\text{if}~j\neq i,
\qquad
r_q^2 \lequiv r_p^2\quad\text{if}~j=i.
\]
Since $\mbf{P}$ is fixed, the right-hand side of each equivalence is uniquely
determined once the parent activation is known. Hence every non-root activation
variable is uniquely determined.

Therefore all activation variables in both copies are uniquely determined by
$\mbf{P}$. The variables $d^1$ and $d^2$ are then uniquely determined by the
leaf activations through
\[
d^b \lequiv \bigand_{\ell\in L^{\neq}} \neg r_\ell^b.
\]
Thus every assignment to $\mbf{P}$ has at most one satisfying extension to the
auxiliary variables, proving the claim.
\end{proof}

\scoresFromCounts*

\begin{proof}
Let $W_i:=U_i\setminus V_i$,
so that $|W_i|=q_i$ and $V_i\cap W_i = \emptyset$.
Since no feature of $W_i$ appears in any set of
$\fml{D}_i^{\mrm{fix}}\cup\fml{D}_i^{\mrm{free}}$, for $R\subseteq U_i$,
the predicate $\cri(i,R\cup\{i\};\fml{E})$ depends only on $R\cap V_i$.

Thus, for every $Q\subseteq V_i$ and every $Z\subseteq W_i$,
\[
\cri(i,Q\cup Z\cup\{i\};\fml{E})
\iff
\cri(i,Q\cup\{i\};\fml{E}).
\]
By definition, for each $k\in\{0,\dots,|V_i|\}$, the quantity $\gamma_i(k)$
counts exactly the sets $Q\subseteq V_i$ of size $k$ such that
\[
\cri(i,Q\cup\{i\};\fml{E})=1.
\]

For $\cp{S}$, if $Q\subseteq V_i$ has size $k$, then for each
$l\in\{0,\dots,q_i\}$ there are exactly $\binom{q_i}{l}$ choices of
$Z\subseteq W_i$ with $|Z|=l$. Each resulting set
$Q\cup Z\cup\{i\}$ has size $k+l+1$, and therefore contributes weight
\[
\frac{1}{n\binom{n-1}{k+l}}.
\]
Summing over all $k$ and $l$ gives
\[
\cp{S}(i;\fml{E})
=
\frac{1}{n}
\sum_{k=0}^{|V_i|}
\gamma_i(k)
\left(
\sum_{l=0}^{q_i}
\frac{\binom{q_i}{l}}{\binom{n-1}{k+l}}
\right).
\]
\end{proof}

\subsection{Additional Experimental Details}
\paragraph{Detailed experimental setup}
The experiments were performed on a MacBook Pro with a 6-core
Intel Core i7 2.6 GHz processor and 16 GB RAM, running macOS Sequoia.

The code was implemented in Python 3.11.2.
We used the PMLB library (\texttt{pmlb==1.0.1.post3}) for dataset retrieval.
Each dataset was split into 80\% training and 20\% testing (\texttt{TEST\_SIZE = 0.2}).
For reproducibility, we used a fixed random seed (\texttt{RANDOM\_STATE = 10}) for all
randomized steps in our experiments, including dataset splitting and random sample selection.

For exact model counting, we used the pre-compiled \texttt{ganak-v2.6.1-mac-x86\_64} binary
to ensure strict compatibility with the local Intel architecture.
An exhaustive list of package dependencies required to replicate these environments
can be found in the \texttt{requirements.txt} file in the attached codebase.

\paragraph{Benchmark and encoding statistics}
%
\begin{table}[bp]
\centering

\begin{tabular}{lrrrrr}
\toprule
Dataset                       & $|N|$ & $|C|$ & $d(T)$ & $|T|$ & $|N_{T}|$ \\
\midrule
chess                         & 36          & 2          & 15            & 99         & 30                              \\
soybean                       & 35          & 18         & 15            & 133        & 26                              \\
tokyo1                        & 44          & 2          & 11            & 75         & 21                              \\
connect\_4                    & 42          & 3          & 15            & 11183      & 42                              \\
kddcup                        & 41          & 23         & 15            & 233        & 33                              \\
waveform\_40                  & 40          & 3          & 15            & 769        & 40                              \\
spambase                      & 57          & 2          & 15            & 337        & 45                              \\
splice                        & 60          & 3          & 14            & 303        & 51                              \\
sonar                         & 60          & 2          & 6             & 35         & 15                              \\
analcatdata\_authorship       & 70          & 4          & 7             & 55         & 19                              \\
coil2000                      & 85          & 2          & 15            & 951        & 75                              \\
dna                           & 180         & 3          & 14            & 321        & 94                              \\
\bottomrule
\end{tabular}

\caption{
Decision tree statistics:
number of features $|N|$, number of classes $|C|$,
tree depth $d(T)$, total number of tree nodes $|T|$,
and number of distinct tested features $|N_T|$.
}
\label{tab:tree-stats}
\end{table}
\begin{table}[bp]
\centering
\setlength{\tabcolsep}{4pt}

\begin{tabular}{lrrrrr}
\toprule
& \multicolumn{2}{c}{ENC1} & \multicolumn{3}{c}{ENC2} \\
\cmidrule(lr){2-3} \cmidrule(lr){4-6}
Dataset & med. $|\var(\Phi_i)|$ & med. $|\cls(\Phi_i)|$ & med. $|V_i|$ & med. $|\cls(\Phi_i^{\mrm{fix}})|$ & med. $|\cls(\Phi_i^{\mrm{free}})|$ \\
\midrule
chess                   & 230   & 532   & 8    & 7  & 6    \\
soybean                 & 294   & 793   & 5    & 5  & 4    \\
tokyo1                  & 173   & 415   & 3    & 3  & 3    \\
connect\_4              & 22410 & 62274 & 32   & 38 & 28 \\
kddcup                  & 501   & 1393  & 12   & 11 & 11   \\
waveform\_40            & 1580  & 4365  & 24   & 23 & 19   \\
spambase                & 721   & 1836  & 25   & 22 & 20   \\
splice                  & 659   & 1682  & 16   & 11 & 10   \\
sonar                   & 87    & 195   & 7    & 5  & 5    \\
analcatdata\_authorship & 131   & 320   & 8    & 7  & 7    \\
coil2000                & 1979  & 5081  & 58   & 70 & 65   \\
dna                     & 738   & 1800  & 22   & 14 & 14   \\
\bottomrule
\end{tabular}

\caption{
Median base CNF size for computing $\cp{U}$ with ENC1
and ENC2. Values are rounded to the nearest integer.
}
\label{tab:base-cnf-stats}
\end{table}
\begin{table}[bp]
\centering

\begin{tabular}{lrrrrrrrr}
\toprule
& \multicolumn{4}{c}{ENC1} & \multicolumn{4}{c}{ENC2} \\
\cmidrule(lr){2-5} \cmidrule(lr){6-9}
& \multicolumn{2}{c}{Base Formula} & \multicolumn{2}{c}{Card. Constraint} & \multicolumn{2}{c}{Base Formula} & \multicolumn{2}{c}{Card. Constraint} \\
\cmidrule(lr){2-3} \cmidrule(lr){4-5} \cmidrule(lr){6-7} \cmidrule(lr){8-9}
Dataset & $|N_T|$ & med. $|\cls|$ & aux. vars & aux. cls. & med. $|V_i|$ & med. $|\cls|$ & aux. vars & aux. cls. \\
\midrule
chess                   & 30 & 532   & 296  & 1168 & 8    & 7  & 48  & 106  \\
soybean                 & 26 & 793   & 248  & 900  & 5    & 5  & 24  & 46   \\
tokyo1                  & 21 & 415   & 188  & 610  & 3    & 3  & 5   & 10   \\
connect\_4              & 42 & 62274 & 460  & 2184 & 32   & 40 & 320 & 1314 \\
kddcup                  & 33 & 1393  & 334  & 1392 & 12   & 11 & 88  & 222  \\
waveform\_40            & 40 & 4365  & 432  & 1994 & 24   & 23 & 224 & 778  \\
spambase                & 45 & 1836  & 502  & 2484 & 25   & 22 & 236 & 838  \\
splice                  & 51 & 1682  & 586  & 3138 & 16   & 11 & 128 & 370  \\
sonar                   & 15 & 195   & 118  & 330  & 7    & 5  & 40  & 84   \\
analcatdata\_authorship & 19 & 320   & 164  & 508  & 8    & 7  & 48  & 106  \\
coil2000                & 75 & 5081  & 944  & 6496 & 58   & 71 & 684 & 3992 \\
dna                     & 94 & 1800  & 1248 & 9992 & 22   & 14 & 200 & 664  \\
\bottomrule
\end{tabular}

\caption{
Base formula size and cardinality encoding overhead for computing
$\cp{S}$ with ENC1 and ENC2.
Values are rounded to the nearest integer.
}
\label{tab:cpS-extra-stats}
\end{table}
%
Tables~\ref{tab:tree-stats}--\ref{tab:cpS-extra-stats} provide additional
details on the retained benchmarks and the generated CNF formulas.
Table~\ref{tab:tree-stats} reports the main statistics of the learned decision trees,
including the number of input features $|N|$, number of classes $|C|$, tree depth
$d(T)$, number of tree nodes $|T|$, and number of distinct tested features $|N_T|$.

Table~\ref{tab:base-cnf-stats} compares the median base formula sizes for
computing $\cp{U}$. For ENC1, the table reports the number of
variables and clauses in the generic two-copy formula $\Phi_i$. For
ENC2, the two monotone CNFs $\Phi_i^{\mrm{fix}}$
and $\Phi_i^{\mrm{free}}$ share the selector set $V_i$ and introduce no
auxiliary variables. We therefore report median $|V_i|$ together with the
median numbers of clauses in $\Phi_i^{\mrm{fix}}$ and $\Phi_i^{\mrm{free}}$.
These statistics show that the reduced disagreement-set formulas are usually
much smaller than the generic two-copy formulas at the base CNF level.
Formula statistics include encodings for queries that return zero without model counting.

Table~\ref{tab:cpS-extra-stats} gives cardinality encoding overheads
for the representative constraint $\sum_j P_j=\lfloor m/2\rfloor$, where
$m$ is the number of selector variables in the constraint. For
ENC1, $m=|N_T|$. For ENC2, $m=|V_i|$.
The table reports base formula statistics together with the number of auxiliary
variables and clauses introduced by the \texttt{totalizer} encoding. For ENC2,
the reported median base clause count is computed as the median of
\[
\max\{|\cls(\Phi_i^{\mrm{fix}})|, |\cls(\Phi_i^{\mrm{free}})|\}
\]
over the evaluated queries.

The numbers in Table~\ref{tab:cpS-extra-stats} show that the cardinality encoding
can dominate the base formulas: even when ENC2 uses a smaller selector
set $V_i$, the \texttt{totalizer} encoding can introduce hundreds of auxiliary variables and
thousands of clauses. The auxiliary variables must be projected away, while the
additional clauses still affect the projected model counting computation.

\paragraph{Additional median runtime plots}
%
\begin{figure}[h]
    \centering
    \includegraphics[width=0.48\linewidth]{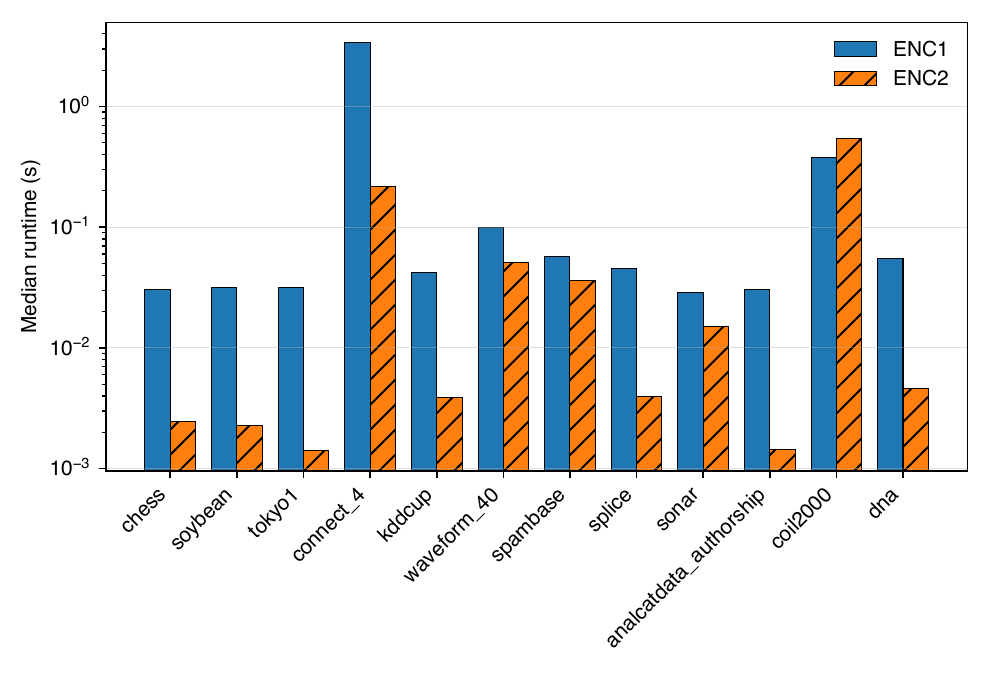}
    \hfill
    \includegraphics[width=0.48\linewidth]{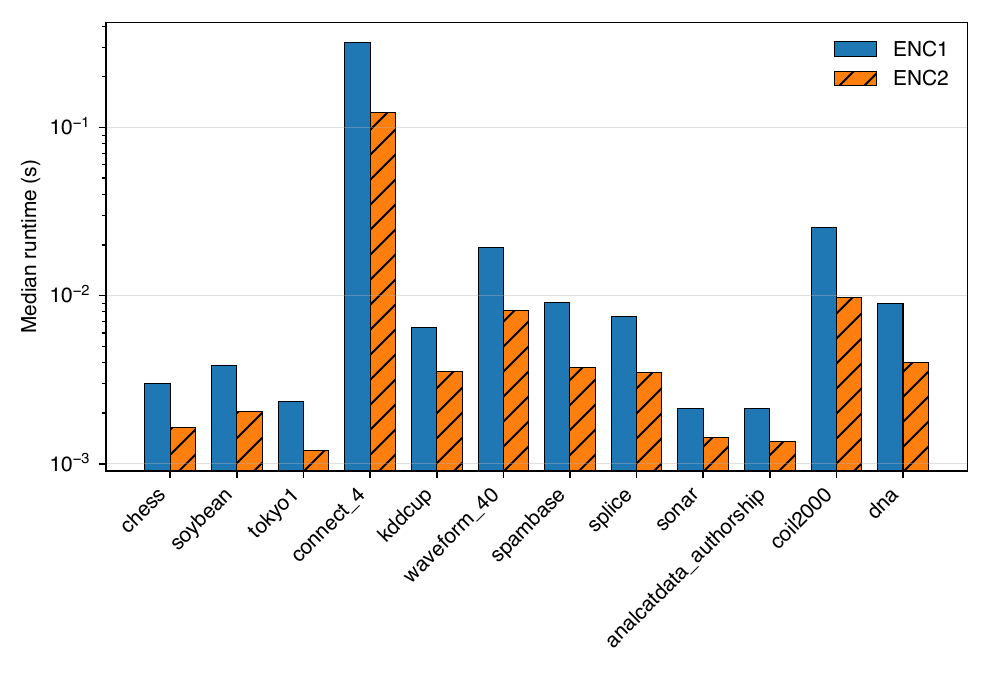}
    \caption{
    Median runtime comparison by dataset between ENC1 and
    ENC2, over jointly solved queries.
    Left: $\cp{U}$. Right: $\cp{S}$.
    }
    \label{fig:median-runtime}
\end{figure}
%
Figure~\ref{fig:median-runtime} reports the dataset-level median runtime
comparison. The left panel shows results for $\cp{U}$, and the right panel
shows results for $\cp{S}$. For $\cp{U}$, ENC2 has a smaller
median runtime on 11 of the 12 datasets; ENC1 has a smaller median on
\texttt{coil2000}. For $\cp{S}$, ENC2 has a smaller median runtime
on jointly solved queries in all 12 datasets.

\paragraph{Feature rankings induced by $\cp{U}$ and $\cp{S}$}
%
\begin{table}[bp]
\centering

\begin{tabular}{lrrrr}
\toprule
Dataset & Eligible & Median $\tau_b$ & Q1 $\tau_b$ & Q3 $\tau_b$ \\
\midrule
chess                   & $30/30$ & 1.00 & 1.00 & 1.00 \\
soybean                 & $30/30$ & 1.00 & 1.00 & 1.00 \\
tokyo1                  & $30/30$ & 1.00 & 1.00 & 1.00 \\
connect\_4              & $14/30$ & 1.00 & 1.00 & 1.00 \\
kddcup                  & $30/30$ & 1.00 & 1.00 & 1.00 \\
waveform\_40            & $26/30$ & 1.00 & 0.92 & 1.00 \\
spambase                & $27/30$ & 1.00 & 0.96 & 1.00 \\
splice                  & $26/30$ & 1.00 & 1.00 & 1.00 \\
sonar                   & $30/30$ & 1.00 & 1.00 & 1.00 \\
analcatdata\_authorship & $30/30$ & 1.00 & 1.00 & 1.00 \\
coil2000                & $1/30$  & --   & --   & --   \\
dna                     & $18/30$ & 1.00 & 1.00 & 1.00 \\
\bottomrule
\end{tabular}

\caption{Agreement between the feature rankings induced by $\cp{U}$ and
$\cp{S}$. An instance is eligible when both criticality probabilities are
successfully computed for all sampled features. The median and quartiles are
computed over eligible instances with defined Kendall's $\tau_b$; a dash
indicates that no such instance is available.
}
\label{tab:rank-agreement}
\end{table}
%
Using the ENC2 results with \texttt{totalizer} for $\cp{S}$,
we compare the rankings induced by $\cp{U}$ and $\cp{S}$ for each instance
over the 15 sampled features using Kendall's $\tau_b$~\cite{kendall1938new}.
Kendall's $\tau_b\in[-1,1]$ measures pairwise ranking agreement while accounting
for ties, where $1$ indicates identical orderings, $0$ indicates no ordinal
association, and $-1$ indicates reversed orderings. We retain only instances
where both criticality probabilities are successfully computed for every sampled feature.
As shown in Table~\ref{tab:rank-agreement}, 292 of the 360 instances are
eligible, and $\tau_b$ is defined for 286 of them. For the remaining six
eligible instances, one of the two quantities takes the same value for all 15 sampled features
and therefore induces no feature ordering, making $\tau_b$ undefined. Ranking
agreement is very high: the overall median $\tau_b$ is $1.00$, and 253 of the
286 defined comparisons yield identical rankings. Each of the remaining 33
instances contains at least one pairwise order reversal. In the 253 perfectly
agreeing instances, the two quantities differ numerically but induce the same feature
ranking. For \texttt{coil2000}, only one instance is eligible and its $\tau_b$
is undefined, so no dataset-level ranking comparison is reported.

\paragraph{Alternative cardinality encodings}
%
\begin{figure*}[bp]
    \centering
    \includegraphics[width=0.48\linewidth]{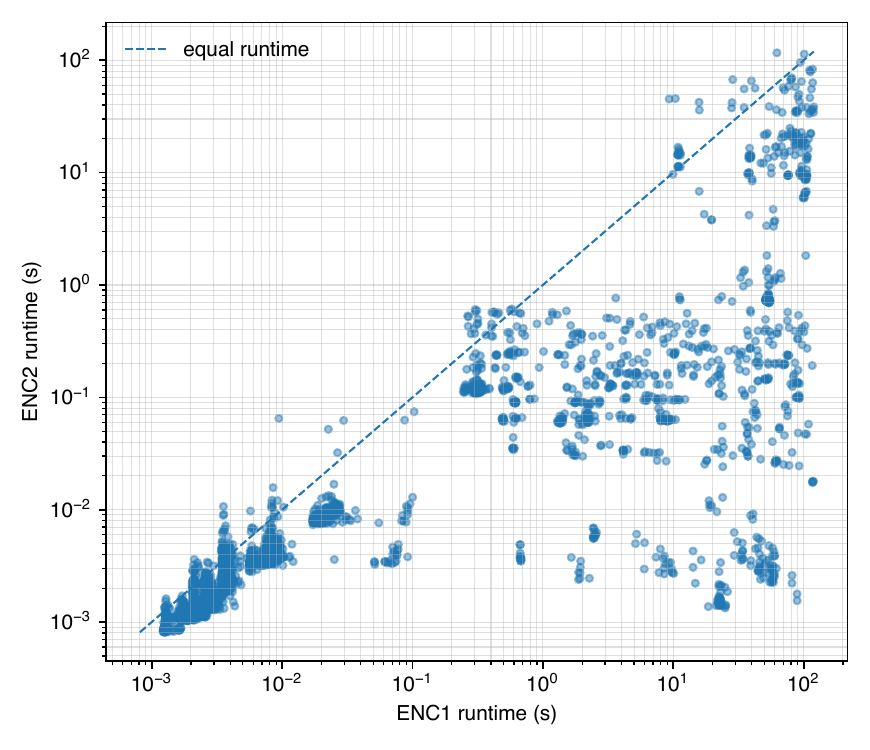}
    \hfill
    \includegraphics[width=0.48\linewidth]{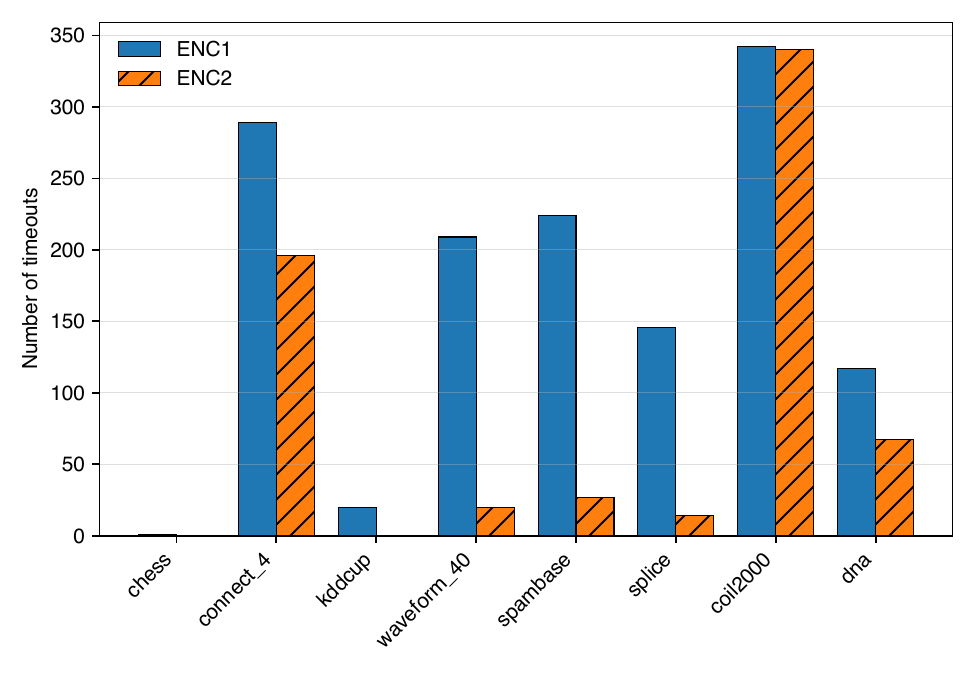}
    \caption{
    Runtime comparison between ENC1 and ENC2 under the
    \texttt{kmtotalizer} cardinality encoding for $\cp{S}$.
    Left: per-query runtime comparison over jointly solved queries.
    Right: timeout counts by dataset, omitting datasets with no
    timeouts for either encoding.
    }
    \label{fig:kmtotalizer_cps}
\end{figure*}
\begin{figure*}[bp]
    \centering
    \includegraphics[width=0.48\linewidth]{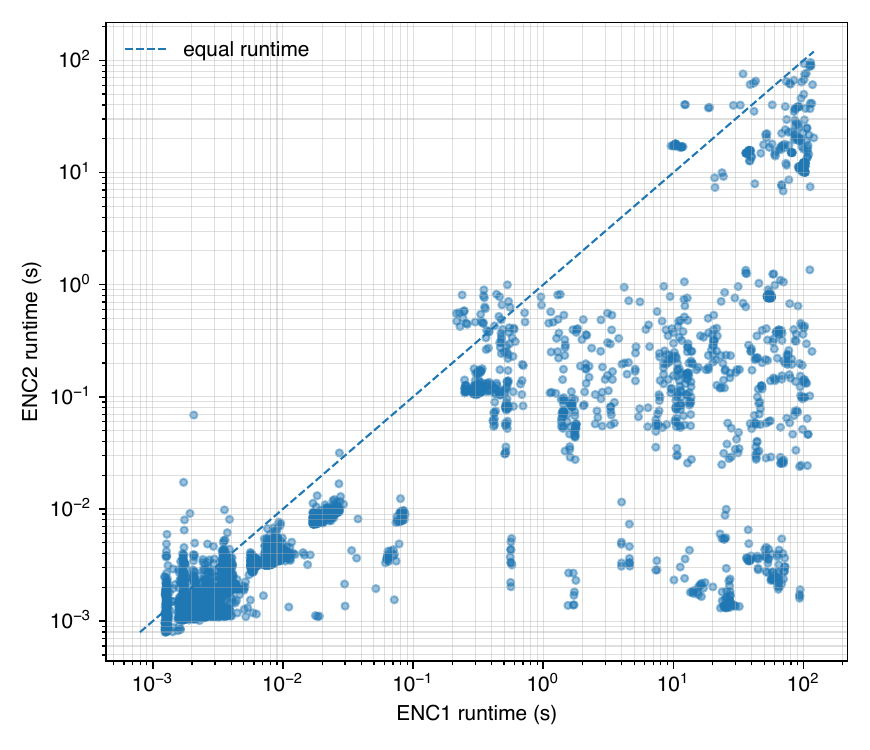}
    \hfill
    \includegraphics[width=0.48\linewidth]{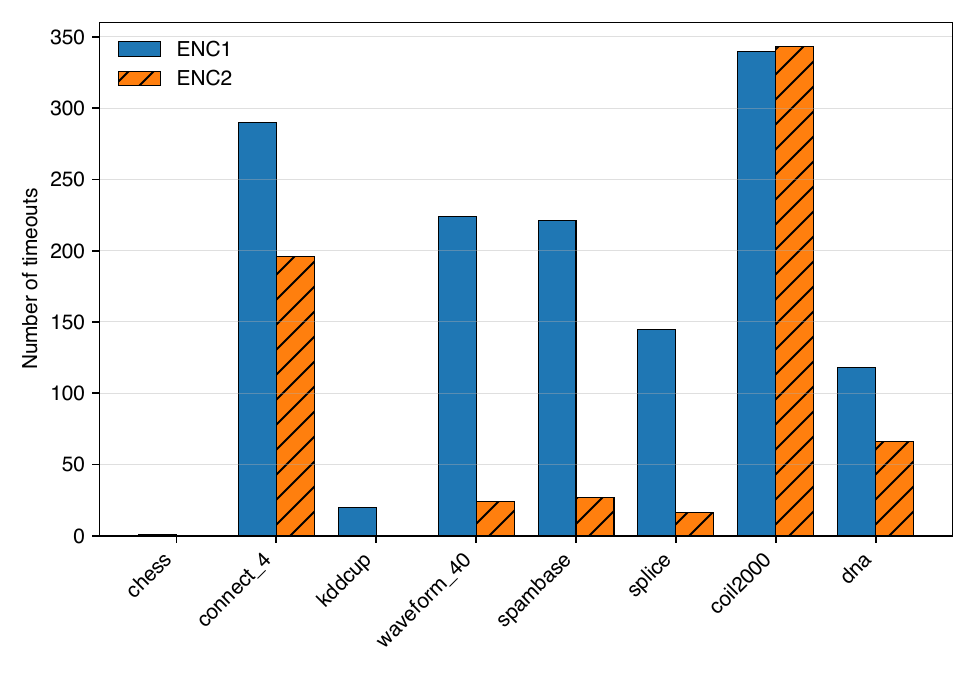}
    \caption{
    Runtime comparison between ENC1 and ENC2 under the
    \texttt{mtotalizer} cardinality encoding for $\cp{S}$.
    Left: per-query runtime comparison over jointly solved queries.
    Right: timeout counts by dataset, omitting datasets with no
    timeouts for either encoding.
    }
    \label{fig:mtotalizer_cps}
\end{figure*}
%
We also evaluated \texttt{kmtotalizer} as an alternative to the
\texttt{totalizer} encoding used in the main experiments.
Out of $5400$ $\cp{S}$ queries, $4016$ are solved by both ENC1 and ENC2
within the time limit, compared with $3891$ when using
\texttt{totalizer}; thus, \texttt{kmtotalizer} yields $125$ additional
jointly solved queries. Among these jointly solved queries, ENC2 is
faster on $3841$ queries, whereas ENC1 is faster on $175$ queries.
Figure~\ref{fig:kmtotalizer_cps} further shows that timeouts are
dataset-dependent. ENC2 has $664$ timeouts, compared with $1348$ for ENC1.

We further evaluated \texttt{mtotalizer} (see Figure~\ref{fig:mtotalizer_cps}).
There are $4001$ jointly solved queries, $110$ more than with \texttt{totalizer}.
ENC2 is faster on $3752$ of these queries, whereas ENC1 is faster on $249$.
ENC2 has $672$ timeouts, compared with $1359$ for ENC1.
However, ENC1 has fewer timeouts than ENC2 on \texttt{coil2000}.

These results are consistent with the main-paper conclusion that
computing $\cp{S}$ remains bottlenecked by projected model counting under
exactly-$k$ cardinality constraints, even when using \texttt{kmtotalizer} or
\texttt{mtotalizer}.

\end{document}